\documentclass[10pt,twocolumn,letterpaper]{article}
\usepackage{times}
\usepackage[dvipsnames]{xcolor}
\usepackage{graphicx,amsmath,amssymb,booktabs}
\usepackage[numbers,sort&compress]{natbib}
\usepackage[format=plain,labelformat=simple,labelsep=period,font=small,compatibility=false]{caption}
\usepackage[hyphens]{url}
\usepackage{enumitem,algorithm,algpseudocode,placeins,microtype}
\definecolor{linkblue}{rgb}{0.21,0.49,0.74}
\usepackage[pagebackref,breaklinks,colorlinks,allcolors=linkblue]{hyperref}

\setlist[itemize]{noitemsep,leftmargin=*,topsep=0em}
\renewcommand{\textfraction}{0.01}

\renewcommand{\dblfloatpagefraction}{0.99}
\renewcommand{\dbltopfraction}{0.99}
\makeatletter
\def\@maketitle{
  \newpage
  \null
  \vskip .375in
  \begin{center}
    {\Large \bf \@title \par}
    \vspace*{24pt}{
      \large
      \lineskip .5em
      \begin{tabular}[t]{c}
        \@author\space
      \end{tabular}
      \par
    }
    \vskip .5em
    \vspace*{12pt}
  \end{center}
}
\def\abstract{\centerline{\large\bf Abstract}\vspace*{12pt}\noindent\it\ignorespaces}

\font\headingfont=ptmb scaled 1100
\def\papersection{\@startsection{section}{1}{\z@}
  {-10pt plus -2pt minus -2pt}{7pt}{\large\bf}}
\def\paperssect#1{\papersection*{#1}}
\def\papersect#1{\papersection{\texorpdfstring{\hskip -1em.~}{}#1}}
\def\section{\@ifstar\paperssect\papersect}
\def\papersubsection{\@startsection{subsection}{2}{\z@}
  {-8pt plus -2pt minus -2pt}{5pt}{\headingfont}}
\def\subsection#1{\papersubsection{\texorpdfstring{\hskip -1em.~}{}#1}}
\makeatother

\newcommand{\thetitle}{Classifying Heads by Stability over Long Rollouts: Training-Free Sparse Attention for Autoregressive Video Diffusion}
\title{\thetitle}

\author{
  Yihan Guo\textsuperscript{*}\qquad
  Xin Liu\textsuperscript{*}\qquad
  Yanqing Zhu\qquad
  Mu Xu\\
  Amap, Alibaba Group\qquad {\small \textsuperscript{*}Equal contribution.}
}

\begin{document}
\maketitle

\begin{abstract}
Sparse attention can accelerate autoregressive (AR) video diffusion. Existing methods face two challenges in long-form generation. First, identifying important key--value (KV) tiles remains difficult in a long rollout generation process, and selection errors can be accumulated as later chunks depend on earlier outputs. Second, online tile selection and KV cache compression can offset the time saved by sparse attention. To address both challenges, we track how much attention mass fixed relative KV-tile positions retain over a long rollout up to 30 seconds in LongLive on 1,000 prompts distinct from the prompts used to select the fixed tiles. For many heads, coverage remains high as the window advances. In some cases, coverage drops sharply in later chunks even when the same positions capture most of the attention early on. Guided by these observations, we introduce a training-free sparse attention method for long rollout AR models. The proposed method reuses offline tile selections for stable heads and prunes older tile accesses when spatial selections overlap. For the remaining heads, we calibrate per-query-tile budgets offline and select only the tile positions online. Compared with full attention, our method achieves a diffusion speedup of \(1.74\times\) on 30-second LongLive videos, with the best fidelity to full-attention outputs among the sparse methods.
Our code is available at \url{https://github.com/amap-cvlab/RiffAttention}.
\end{abstract}

\section{Introduction}

Autoregressive (AR) video diffusion models have attracted growing interest for interactive applications. LongLive~\cite{yang2025longliverealtimeinteractivelong} lets users steer an ongoing video with new text prompts, while Matrix-Game 2.0~\cite{he2026matrixgame20opensourcerealtime} generates game scenes in response to keyboard and mouse inputs. These applications require models to generate frames at least as fast as they are played back. On a single NVIDIA H100, for example, LongLive generates \(832 \times 480\) video at 20.7 diffusion Frames Per Second (FPS), exceeding its native playback rate of 16 FPS~\cite{yang2025longliverealtimeinteractivelong}. Reducing the cost per frame would make it easier to sustain real-time generation on a wider range of GPUs. In our profiling of LongLive on an H100 with FlashAttention-2~\cite{dao2023flashattention2fasterattentionbetter}, attention accounts for 49.55\% of the total diffusion runtime, making it a direct target for improving throughput within a fixed compute budget.
Prior work has pursued this direction through sparse attention,
achieving speedups in both bidirectional and AR video diffusion
models~\cite{pmlr-v267-zhang25m,xia2025trainingfreeadaptivesparseattention,lv2026lightforcingacceleratingautoregressive,xu2026sparseforcingnativetrainable}.

Sparse attention for AR video generation faces two challenges, especially over long rollouts. \textbf{Selection accuracy over long rollouts.} Missing important tiles can degrade the current chunk, which then conditions subsequent chunks~\cite{lv2026lightforcingacceleratingautoregressive}. In our experiments, several sparse baselines produce plausible early frames but show visible degradation later in the rollout. \textbf{Online overhead.} Selecting tiles or compressing the Key-Value (KV) cache during generation can offset the time saved by sparse attention. With only four denoising steps per chunk in our models, there are few opportunities to amortize selection costs across steps.

To address these two challenges, our design starts with an empirical study of how AR attention evolves over long rollouts. Across 1,000 prompts and 30-second LongLive rollouts, we examine which attention patterns recur and where they change as generation proceeds. These observations guide two design choices. For accuracy, we establish a small calibration prompt set to collect the fraction of dense attention mass throughout each rollout in an offline manner, and then use it as our criterion for online tile selection. For speed, we use recurring patterns to move selection work offline wherever possible, reserving online computation for decisions that depend on the current content.

Our analysis in LongLive yields four observations. First, for most heads, fixed relative KV tile positions retain high attention mass across prompts and throughout a long rollout. Second, for some heads, fixed tile positions capture substantial attention mass early in a long rollout but much less in later chunks. Third, in LongLive, we quantify the extra tile selections incurred by a shared per-head budget at a fixed per-query-tile coverage target. Fourth, some heads repeatedly attend to the same spatial regions across multiple historical latents, creating overlap among their selected tiles.

Building on these observations, we introduce a training-free sparse attention method for long-form AR video generation. Our contributions are threefold:
\begin{itemize}
    \item \textbf{Sparse attention guided by long rollout stability.}
    We propose a training-free sparse attention strategy that exploits
    the persistence of attention at relative cache positions across
    generation chunks. It moves reusable tile selections offline and
    reserves online selection for heads whose attended regions change
    during a long rollout generation.

    \item \textbf{Pruning historical attention through spatial overlap.}
    We exploit the tendency of some heads to attend to the same spatial
    regions across historical latents. We use this overlap to skip older
    {KV}-tile accesses when recent and earlier latents draw attention
    to similar locations.
    \item \textbf{Experimental validation.} Compared with full attention, our method achieves diffusion speedups of \(1.74\times\) for 30-second LongLive generation and \(1.52\times\) for 5-second Self Forcing~\cite{huang2025self}. On both models, our method achieves the best fidelity scores among all evaluated sparse-attention methods. In the long rollout generation, our method closely matches the full-attention approach in preserving the subject’s appearance.
\end{itemize}

\section{Related Work}
\label{sec:related_work}

\subsection{Sparse Attention for Bidirectional Video Diffusion}

Early work on sparse attention for video generation focused mainly on
bidirectional diffusion models.

Sparse attention for bidirectional video diffusion exploits both structure and content. STA~\cite{pmlr-v267-zhang25m} and Radial Attention~\cite{li2025radialattentiononlogn} use locality-based patterns, while SVG~\cite{pmlr-v267-xi25c} selects spatial or temporal patterns online. Other methods calibrate attention masks offline~\cite{yehezkel2026acceleratingtexttovideogenerationcalibrated,li2026compactattentionexploitingstructured,zhou2026scalingattentiondiscoveringintrinsicsparse} or reuse sparsity decisions across denoising steps~\cite{shmilovich2025liteattentiontemporalsparseattention,zheng2026heartexploitingheadheterogeneity}.

Content-adaptive methods identify important attention tiles through two-stage filtering~\cite{pmlr-v267-zhang25ch}, antidiagonal sampling~\cite{pmlr-v267-xu25ag}, pooled Query-Key (QK) scores~\cite{shen2025draftattentionfastvideodiffusion}, or hierarchical scoring with mask reuse~\cite{hu2026dfsattndynamicfinegrainedsparse}. SVG2~\cite{yang2026sparsevideogen2acceleratevideo} retrieves relevant key clusters for each query cluster after semantic clustering, while SVOO~\cite{luo2026attentionsparsityinputstabletrainingfree} combines offline layer-wise budgets with online QK co-clustering.

Direct transfer to AR generation is limited. Masks designed for joint clip denoising must accommodate a rolling KV cache, and sparsification errors in one chunk can affect later chunks. In AR models with only four denoising steps per chunk, cross-step reuse also has little room to amortize mask construction. These constraints motivate low-overhead KV tile selection tailored to the evolving AR context.

\subsection{Sparse Attention for AR Video Diffusion}

Several AR methods tailor historical context to each head. Dummy Forcing~\cite{guo2026efficientautoregressivevideodiffusion} assigns head-specific context lengths, Forcing-KV~\cite{ji2026forcingkvhybridkvcache} combines structured pruning with similarity-based cache compression, and HeadCast~\cite{shen2026headcastcastingattentionheads} assigns cache policies by head type. Focused Forcing~\cite{cai2026focusedforcingcontentawareperframe} sets per-head budgets and selects history separately for each query frame.

Other methods exploit content relevance or temporal redundancy. For each query tile, Light Forcing~\cite{lv2026lightforcingacceleratingautoregressive} selects frames and then blocks within the selected frames. FAST-AR~\cite{samuel2026fastautoregressivevideodiffusion} combines temporal cache merging with approximate nearest-neighbor attention, while DASA~\cite{he2026dynamicsawaresparseattentionefficient} retains dynamic features and adapts computation to local motion. Trainable approaches include Sparse Forcing~\cite{xu2026sparseforcingnativetrainable}, which learns which spatiotemporal tiles to retain in persistent memory and which to select within a local window, and MonarchRT~\cite{agarwal2026monarchrtefficientattentionrealtime}, which fine-tunes models with Monarch-structured attention.

Two challenges remain for AR sparse attention. First, accurately identifying important KV tiles remains difficult. The gradual quality degradation observed in long rollouts suggests that some selections miss important interactions whose effects accumulate over time. Second, selecting frames or tiles online and compressing the KV cache both take time, reducing the speedup from sparse attention.

\section{Preliminaries}
\label{sec:preliminaries}

\paragraph{Tiled attention.}
In AR video generation, queries $Q$ come from the current generation chunk, while keys $K$ and values $V$ comprise cached history and the current chunk.
For a single attention head of dimension $d$, we partition $Q$ into query tiles $Q_q$ containing $B_q$ query vectors, and $K,V$ into paired KV tiles $(K_j,V_j)$ containing $B_k$ key--value pairs.
The score block $Q_qK_j^\top/\sqrt{d}$ therefore forms a $B_q\times B_k$ QK tile.
FlashAttention~\cite{dao2023flashattention2fasterattentionbetter} processes these tiles using online softmax, computing exact attention without materializing the full attention matrix in GPU memory.
\begin{figure}[t]
    \centering
    \includegraphics[width=\linewidth]{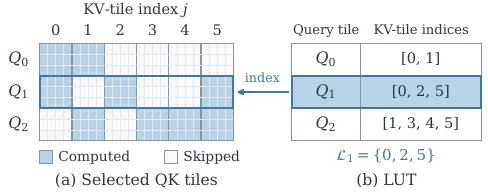}
    \caption{QK tiles and their LUT representation.
    (a) Each coarse cell is a QK tile containing scores between $B_q$ queries and $B_k$ keys.
    (b) Each LUT entry lists the selected {KV}-tile indices for one query tile; the kernel uses these indices to visit the selected tiles.
    }
    \label{fig:tile_lut_mechanism}
\end{figure}

\paragraph{Lookup Table (LUT).}
The LUT maps each query tile $Q_q$ to the indices of its selected KV tiles:
\begin{equation}
    \mathcal{L}_q = \{j \mid \text{QK tile }(q,j)\text{ is selected}\}.
    \label{eq:lut_definition}
\end{equation}
In Fig.~\ref{fig:tile_lut_mechanism}(a,b), the highlighted entry $\mathcal{L}_1=\{0,2,5\}$ instructs the kernel to visit $(K_0,V_0)$, $(K_2,V_2)$, and $(K_5,V_5)$ for $Q_1$.
The kernel utilizing LUT computes the corresponding QK tiles and accumulates weighted values, skipping the other tiles in that row.
To leverage the high-efficiency computation pipeline built by FlashAttention, the method proposed in this research is established on the foundation of implementing sparse attention given LUTs.

\section{Observation and Motivation}
\label{sec:observation}

\begin{figure*}[t]
    \centering
    \includegraphics[width=\textwidth]
    {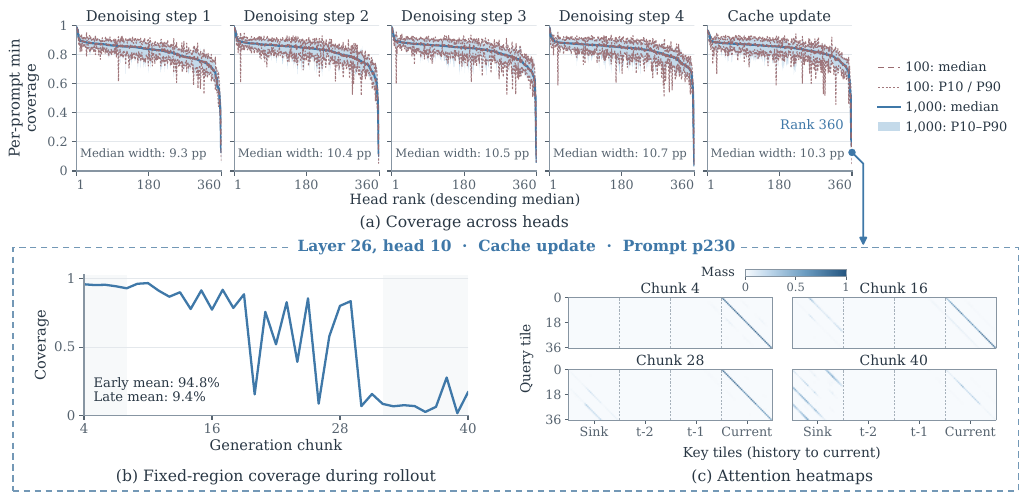}
    \caption{
    Cross-prompt stability of attention coverage.
    (a) For each head, we summarize its per-prompt minimum
    coverage over generation chunks 4--40.
    For 100 prompts, the dashed red line shows the median and the dotted red lines show P10 and P90. For 1,000 prompts, the solid blue line shows the median and the shaded blue band spans P10–P90.
    Within each attention phase, both sets use the same head order,
    determined by descending median coverage on 1,000 prompts.
    Width annotations report the median P10--P90 band width
    across heads for the 1,000-prompt set (pp indicates percentage points).
    (b) Attention-mass coverage of fixed selected regions during rollout.
    Gray regions mark chunks 4--8 and 32--40,
    with mean coverage of 94.8\% and 9.4\%, respectively.
    (c) Dense attention heatmaps at chunks 4, 16, 28,
    and 40, showing a shift from the current chunk
    toward the sink chunk.
    }
    \label{fig:coverage_quantiles}
\end{figure*}

\subsection{Experimental Setup}
\paragraph{Model and tile attention mass.}
We use LongLive 1.0~\cite{yang2025longliverealtimeinteractivelong},
with 30 layers and 12 heads per layer.
We name the four denoising steps and the cache update in each chunk as five \emph{attention phases} in this research for clarity.
For each prompt, we generate 40 chunks with dense attention and seed~0.
Following Sec.~\ref{sec:preliminaries}, $q$ indexes query tile $Q_q$,
and $j$ indexes the paired KV tiles $(K_j,V_j)$ at a logical
cache position. For a given prompt $p$, chunk $t$, phase $s$, and
layer--head pair $h$, let $A(u,v)$ denote the dense attention
probability from query $u$ to key $v$. The mass assigned from $Q_q$
to $K_j$ is
\begin{equation}
    a_{p,t}^{s,h}(q,j)
    = \frac{1}{n_q}\sum_{u\in Q_q}\sum_{v\in K_j} A(u,v),
    \label{eq:obs_tile_mass}
\end{equation}
where the sums run over valid tokens and $n_q$ counts the valid
queries in $Q_q$. Each row of $A$ sums to one over all valid, unmasked keys, so $\sum_j a_{p,t}^{s,h}(q,j)=1$.

\paragraph{Offline LUT construction.}
At chunk $t_0=4$, when LongLive’s default KV window first fills, we average the tile masses over a calibration set
$\mathcal{P}_{\mathrm{cal}}$,
\begin{equation}
    \bar a^{s,h}(q,j)
    = \frac{1}{|\mathcal{P}_{\mathrm{cal}}|}
      \sum_{p\in\mathcal{P}_{\mathrm{cal}}} a_{p,t_0}^{s,h}(q,j).
    \label{eq:obs_calibration_mass}
\end{equation}
For each $(s,h,q)$, let $\pi_1,\pi_2,\ldots$ index the KV
tiles in decreasing order of $\bar a^{s,h}(q,j)$. We form the
LUT entry in Eq.~\eqref{eq:lut_definition} by taking the
shortest prefix whose cumulative mean mass reaches
$\tau_{\mathrm{cal}}=0.9$,
\begin{equation}
    \begin{aligned}
        k_q^{s,h}
        &= \min\Bigl\{m :
            \sum_{i=1}^{m}\bar a^{s,h}(q,\pi_i)
            \geq \tau_{\mathrm{cal}}\Bigr\},\\
        \mathcal{L}_q^{s,h}
        &= \{\pi_1,\ldots,\pi_{k_q^{s,h}}\}.
    \end{aligned}
    \label{eq:obs_lut_construction}
\end{equation}

\paragraph{Coverage on held-out prompts.}
We freeze $\mathcal{L}_q^{s,h}$ across prompts and chunks and
evaluate it on 1,000 prompts disjoint from the calibration set.
At each chunk $t\in\{4,\ldots,40\}$, we measure how much of the
original dense attention mass falls on the selected tiles. Averaging
equally over the $N_Q=37$ query tiles gives the head-level coverage
\begin{equation}
    c_{p,t}^{s,h}
    = \frac{1}{N_Q}\sum_{q=0}^{N_Q-1}
      \sum_{j\in\mathcal{L}_q^{s,h}} a_{p,t}^{s,h}(q,j).
    \label{eq:obs_head_coverage}
\end{equation}
\subsection{Observation 1: Stable Attention Regions}
\label{sec:obs_stable_regions}

\emph{In AR video generation, many heads consistently concentrate
a large fraction of their attention mass within fixed regions across
prompts and generation chunks.}

To examine this phenomenon, we use the calibrated LUTs
$\mathcal{L}_q^{s,h}$ as fixed probes of each head's attention
regions.
For each prompt, we first compute the minimum coverage over
the observed chunks and then summarize these minima across
prompts:
\begin{equation}
    \begin{aligned}
        w_p^{s,h}
        &= \min_{t\in\mathcal{T}} c_{p,t}^{s,h},\\
        u_\alpha^{s,h}
        &= \operatorname{Quantile}_{\alpha}
        \left(
            \{w_p^{s,h}:p\in\mathcal{P}_{\mathrm{eval}}\}
        \right),
    \end{aligned}
    \label{eq:obs_persistent_coverage}
\end{equation}
where $\mathcal{T}=\{4,\ldots,40\}$.
A high $w_p^{s,h}$ indicates that the selected regions retain
substantial attention mass at every observed chunk for
prompt $p$, rather than only on average.

Fig.~\ref{fig:coverage_quantiles}(a) depicts the distribution of minimum coverage for 100 and 1,000 prompts during five attention phases.
The 100 prompts used for policy calibration are a subset of the 1,000 prompts.
All 1,000 are disjoint from the calibration prompts used to construct the LUTs.
For a substantial subset of heads, the attention regions selected during calibration continue to capture a large fraction of attention mass, and the narrow P10-P90 ranges show that this coverage varies little across prompts.

The median curves and percentile ranges remain closely aligned when the evaluation
set expands from 100 to 1,000 prompts. The median absolute change in
per-head P50 ranges from 0.33 to 0.40 percentage points across the
five phases, suggesting that the reuse pattern observed on the initial
100 prompts persists in the larger set.
\subsection{Observation 2: Temporally Varying Attention Regions}
\label{sec:observation2}

\emph{Some attention heads shift their attention concentration as
\hspace*{0pt}AR generation progresses.}

The lower-coverage heads in
Fig.~\ref{fig:coverage_quantiles}(a) suggest that the
reuse pattern does not hold uniformly.
Fig.~\ref{fig:coverage_quantiles}(b) shows a sharp decline
in fixed-support coverage. The same fixed support captures 94.8\% of the attention
mass on average over chunks 4--8, but only 9.4\% over
chunks 32--40. Panel~(c) shows a shift from attending
primarily to the current chunk to attending strongly to the sink chunk.

Thus, a head's behavior over a short rollout may not
persist during long-form generation.
The previous sparse attention methods that assign a fixed head
category based on short-rollout behavior can consequently
become inappropriate later.
This motivates sparsity strategies that adapt to
changing attention patterns during rollout.

\subsection{Observation 3: Extra Tile Selections under a Shared Per-Head Budget}
\label{sec:observation3}

\emph{
Within the same head, query tiles require substantially
different numbers of KV tiles to reach a common
attention-mass coverage target.
}

Prior work has documented variation in attention concentration across
query tokens and query chunks in bidirectional video diffusion~\cite{chen2026tokenradiusattentionefficient}.
We quantify the cost of a shared budget using the tile layout of
LongLive's rolling KV cache. At chunk~4, when the window first fills,
we average the dense attention mass of each QK-tile pair over
the calibration prompts. For each query-tile position $q$ in
head $h$ and phase $s$, Eq.~\eqref{eq:obs_lut_construction} gives
the length of the shortest ranked prefix $k_q^{s,h}$ that captures at least 90\%
of that row's mean mass. With the ranking for each row held fixed,
the smallest shared budget that meets this target for every row is
$K^{s,h}=\max_q k_q^{s,h}$.

\begin{figure}[t]
    \centering
    \includegraphics[width=\linewidth]
        {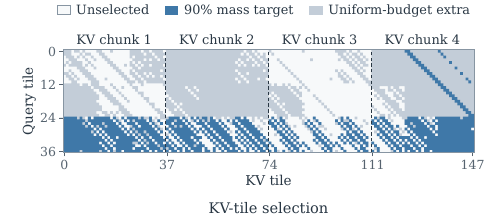}
    \caption{
        Within-head variation in {KV}-tile requirements (layer 2, head 4; first denoising step).
        Dark blue marks the shortest mass-ranked selections
        reaching 90\% coverage of the calibration
        mean; light blue-gray marks additional selections under
        the uniform per-head budget.
    }
    \label{fig:tile_budget_layer2_head4}
\end{figure}

\begin{figure}[t]
    \centering
    \includegraphics[width=\linewidth]
        {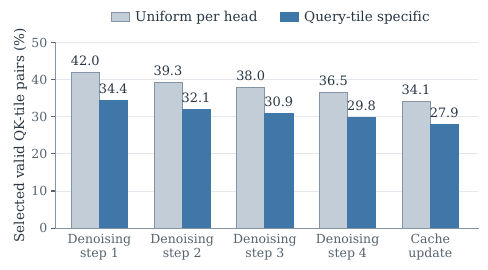}
    \caption{
        Selection budgets aggregated over all 360 heads
        in each attention phase, expressed as percentages
        of all valid QK-tile pairs.
        Both policies meet the same 90\% calibration-mean
        coverage target for every query tile.
    }
    \label{fig:phase_budget_comparison}
\end{figure}

Fig.~\ref{fig:tile_budget_layer2_head4} makes the
mismatch explicit: some query tiles need only 2 KV
tiles, while others require 95.
Assigning 95 to every query tile therefore introduces
many unnecessary selections.
Across all 360 heads,
Fig.~\ref{fig:phase_budget_comparison} shows that, compared with a
uniform per-head budget, query-specific budgets avoid computing an
additional 6.2\%--7.6\% of all valid QK tiles, depending on
the attention phase.

\subsection{Observation 4: Spatial Overlap across Historical Latents}
\label{sec:observation4}

\emph{
For some heads, the selected tiles cover similar spatial regions
across multiple historical latents.
}

\begin{figure}[t]
    \centering
    \includegraphics[width=\linewidth]{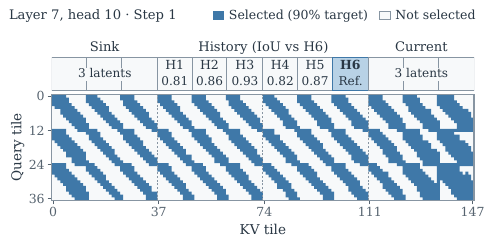}
    \caption{
        Spatial overlap of attention selections across
        historical latents.
        Blue and unfilled cells indicate selected and unselected
        QK tiles, respectively.
        H1--H6 denote historical latents.
        Values below H1--H5 report selection IoU with H6
        after spatial alignment.
    }
    \label{fig:historical_attention_overlap}
\end{figure}

We examine layer~7, head~10 at the first denoising step,
using the LUT $\mathcal{L}_q^{s,h}$ obtained in
Eq.~\eqref{eq:obs_lut_construction}.
Fig.~\ref{fig:historical_attention_overlap} shows
similar selection patterns across the six historical
latents, H1--H6.

We quantify this overlap by expanding selected KV tiles
to valid key-token positions and aligning their relative
spatial coordinates across latents.
Keeping query-tile identities fixed, we compute Intersection-over-Union (IoU)
between each earlier latent's selections and those of H6.
The resulting values for H1--H5 are 0.81, 0.86, 0.93,
0.82, and 0.87, respectively.

\section{Methodology}
\label{sec:methodology}

\subsection{Sparse Attention Framework Overview}
\label{sec:framework_overview}

\begin{figure*}[t]
    \centering
    \includegraphics[width=\textwidth]{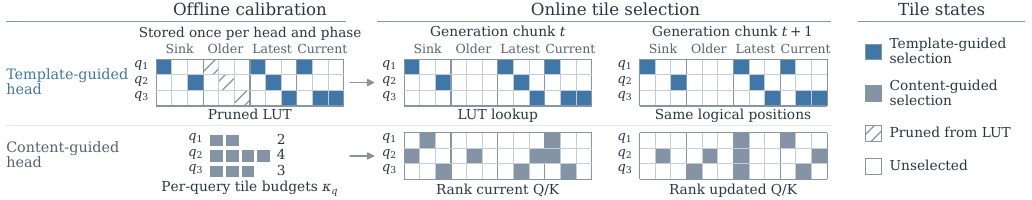}
    \caption{Overview of the proposed sparse attention method.}
    \label{fig:attention_policy}
\end{figure*}

We use attention stability across generation chunks to classify each
head as template-guided or content-guided, separately for each attention phase
(Algorithm~\ref{alg:offline_calibration}). Template-guided heads reuse offline LUTs. When selected regions
overlap strongly across historical latents, we prune older tiles from
these LUTs. Content-guided heads rank KV tiles using the current queries and
keys, then retain the number specified by each query tile's offline
budget. Both branches compute attention on the selected tiles using
the original queries, keys, and values (Algorithm~\ref{alg:online_attention}). Fig.~\ref{fig:attention_policy} depicts a general framework of the proposed sparse attention method.

\begin{algorithm}[t]
\caption{Offline calibration for one head and attention phase}
\label{alg:offline_calibration}
\footnotesize
\begin{algorithmic}[1]
\Require Dense rollouts on $\mathcal P_{\rm cal}$
    and $\mathcal P_{\rm prof}$.
\Ensure Head mode $g$ and mode-specific parameters
    $\widetilde{\mathcal L}$ or $\boldsymbol{\kappa}$.
\State $\mathcal L \gets
    \operatorname{BuildTemplates}(\mathcal P_{\rm cal},t_0)$
\State $\{c_{p,t}\}_{p,t} \gets
    \operatorname{ProfileCoverage}(\mathcal P_{\rm prof},\mathcal L)$
\If{$\operatorname{median}\nolimits_{p\in\mathcal P_{\rm prof}}
    \bigl(\min\nolimits_{t\in\mathcal T_{\rm prof}}c_{p,t}\bigr)
    \geq\tau_{\rm reuse}$}
    \hfill\(\triangleright\) Eq.~\eqref{eq:head_assignment}
    \State $g\gets 1$
    \State $\widetilde{\mathcal L}\gets\mathcal L$
    \State $E\gets
        \{f\mid 1\leq f<F,\ \mathcal R_f\neq\varnothing\}$
    \State $\{J_f\}_{f\in E}\gets
        \operatorname{HistoricalIoU}(\{\mathcal R_f\}_f,E)$
        \hfill\(\triangleright\) Eq.~\eqref{eq:historical_iou}
    \If{$E\neq\varnothing$ and
        $\min\nolimits_{f\in E}J_f>\tau_{\rm iou}$}
        \State $\widetilde{\mathcal L}\gets
            \operatorname{PruneOldHistory}(\mathcal L)$
    \EndIf
    \State \Return $(g,\widetilde{\mathcal L})$
\Else
    \State $g\gets 0$
    \State Rank KV tiles by pooled Q/K for each $(p,t,q)$.
    \State $C_{t,q}(m)\gets
        \operatorname{PrefixMass}
        (\mathcal P_{\rm prof},t,q,m)$
        for each $(t,q,m)$
    \State $\kappa_q\gets
        \operatorname{QueryBudget}(\{C_{t,q}\}_t)$
        for each $q$
        \hfill\(\triangleright\) Eq.~\eqref{eq:dynamic_budget}
    \State \Return $(g,\boldsymbol{\kappa})$
\EndIf
\end{algorithmic}
\end{algorithm}

\subsection{Hybrid Attention Selection}
\label{sec:hybrid_selection}

Following Observations~1 and~2, we check whether each head's
LUT continues to capture a large fraction of attention mass
as generation progresses.
We start from the LUTs $\mathcal L_q^{s,h}$ constructed in
the observation section with the coverage target $\tau_{\mathrm{cal}}$.
We apply the following steps separately to each attention
phase $s$ and layer--head pair $h$, omitting these superscripts below.

\paragraph{Choosing head types.}
We generate videos with full attention using prompts in
$\mathcal P_{\mathrm{prof}}$.
For each head and prompt $p$, we measure its LUT's
coverage $c_{p,t}$ at generation chunks
$t\in\mathcal T_{\mathrm{prof}}$, using the definition
in the observation section.
We first take the lowest coverage across chunks for each prompt,
then take the median of these values across prompts.
A head uses a fixed LUT if this median reaches
$\tau_{\mathrm{reuse}}$:
\begin{equation}
g =
\begin{cases}
1, & \operatorname{median}\nolimits_{p \in \mathcal{P}_{\mathrm{prof}}}
\left(\min\nolimits_{t \in \mathcal{T}_{\mathrm{prof}}} c_{p,t}\right)
\geq \tau_{\mathrm{reuse}}, \\
0, & \text{otherwise}.
\end{cases}
\label{eq:head_assignment}
\end{equation}
Taking the lowest coverage prevents high coverage in early chunks
from hiding a drop later in generation, as seen in Observation~2.
Heads with $g=1$ are classified as \emph{template-guided heads} and
reuse their LUTs during video generation.
The remaining heads are \emph{content-guided heads}, which select
KV tiles online using the current Q/K.
Each head's category is determined before inference and remains fixed.
Content-guided heads can still select different KV tiles as generation proceeds.

\paragraph{Online selection of KV tiles.}
For content-guided heads, we average the Q and K vectors within each
tile and compute dot-product scores $r_{p,t}(q,j)$.
Each query tile $q$ then selects the $\kappa_q$ KV tiles
with the highest scores.
For template-guided heads, we select KV tiles using the pre-determined LUTs.
Finally, the two types of heads select KV tiles as follows:
\begin{equation}
\mathcal S_{p,t,q}=
\begin{cases}
\widetilde{\mathcal L}_q, & g=1,\\[2pt]
\operatorname{TopK}_{j}\!\left(r_{p,t}(q,j),
\kappa_q\right), & g=0.
\end{cases}
\label{eq:hybrid_selection}
\end{equation}
The number $\kappa_q$ is chosen before inference
(Sec.~\ref{sec:query_budgets}).
For template-guided heads, $\widetilde{\mathcal L}_q$ is the LUT entry
after the historical pruning described in
Sec.~\ref{sec:historical_pruning}.

We use dense self-attention for the first few generation chunks,
then switch to sparse self-attention once the KV window is full.
The LUT stores tile positions in this window.
As the window advances, the KV tokens at those positions may change.

\subsection{Query-Specific Sparse Budgets}
\label{sec:query_budgets}

Observation~3 shows that some query tiles need many KV tiles,
while others need only a few.
We therefore assign each query tile its own budget.
Template-guided heads already have different selection lengths in their LUTs;
here we determine the budgets $\kappa_q$ for content-guided heads.

Because content-guided heads rank KV tiles differently from LUT
construction, we determine their budgets using the same
Q/K scores they will use during inference.
Let $C_{t,q}(m)$ be the attention mass captured by the top
$m$ KV tiles for query tile $q$ at chunk $t$, measured with
full attention and averaged over prompts in $\mathcal P_{\mathrm{prof}}$.
Each prompt uses its own Q/K scores to order the tiles.
At each chunk, we find the smallest number of tiles reaching
the mean coverage target $\tau_{\mathrm{dyn}}$.
We then keep the largest required number across chunks:
\begin{equation}
\kappa_q
=\max_{t\in\mathcal T_{\mathrm{prof}}}
\min\left\{m:C_{t,q}(m)\geq\tau_{\mathrm{dyn}}\right\}.
\label{eq:dynamic_budget}
\end{equation}
Each query tile thus gets a budget sufficient for the mean
coverage target at every calibration chunk, without sharing
the largest budget across the head.
We decide \emph{how many} tiles to select before inference,
while content-guided heads decide \emph{which} tiles to select from
the current Q/K during generation.

\subsection{Overlap-Guided Historical Pruning}
\label{sec:historical_pruning}

Following Observation~4, we compare each template-guided head's earlier selections
with those in the latest historical latent $F$.
Let $f=1,\ldots,F$ index the non-sink historical latents from oldest to newest.
Then, let $\mathcal R_f$ contain
the pairs $(q,u)$ covered by the LUT in historical latent $f$, where $q$ is a query
tile index and $u$ is a valid spatial token position within that latent.
For $E=\{f \mid 1 \le f < F,\ \mathcal{R}_f \ne \varnothing\}$, we compute
\begin{equation}
J_f=\frac{|\mathcal R_f\cap\mathcal R_F|}{|\mathcal R_f\cup\mathcal R_F|},
\qquad f\in E.
\label{eq:historical_iou}
\end{equation}

If $E\neq\varnothing$ and $\min_{f\in E}J_f>\tau_{\mathrm{iou}}$,
we remove from each LUT entry the selected KV tiles whose valid tokens lie
entirely in historical latents preceding $F$. This offline update retains
boundary-crossing tiles in $\widetilde{\mathcal L}_q$ and keeps the KV cache intact.
Since Eq.~\eqref{eq:head_assignment} tests the original LUT, coverage after pruning can fall below $\tau_{\mathrm{reuse}}$. In our experiments, pruning speeds up inference with comparable video quality.

\begin{algorithm}[t]
\caption{Attention with the calibrated head}
\label{alg:online_attention}
\footnotesize
\begin{algorithmic}[1]
\Require $Q,K,V$; mode $g$ and parameters
    $\widetilde{\mathcal L}$ or $\boldsymbol{\kappa}$
    from Algorithm~\ref{alg:offline_calibration}.
\Ensure Attention output.
\If{the KV window is not yet full}
    \State \Return $\operatorname{DenseAttention}(Q,K,V)$
\EndIf
\If{$g=1$}
    \State $\mathcal S_{p,t,q}\gets
        \widetilde{\mathcal L}_q$ for each $q$
\Else
    \State $\bar Q\gets\operatorname{TileMean}(Q),\quad
        \bar K\gets\operatorname{TileMean}(K)$
    \State $r_{p,t}\gets\operatorname{TileScores}(\bar Q,\bar K)$
    \State $\mathcal S_{p,t,q}\gets
        \operatorname{TopK}_{j}\!
        \left(r_{p,t}(q,j),\kappa_q\right)$ for each $q$
        \hfill\(\triangleright\) Eq.~\eqref{eq:hybrid_selection}
\EndIf
\State \Return $\operatorname{SparseAttention}
    (Q,K,V,\mathcal S_{p,t})$
\end{algorithmic}
\end{algorithm}

\section{Experiments}

\begin{table*}[t]
    \centering
    \caption{
        Comparison of video generation quality and efficiency on
        LongLive and Self Forcing.
        The VBench column reports VBench-Long for LongLive and standard VBench for Self Forcing.
        Diff. and E2E denote diffusion-loop and end-to-end measurements, respectively.
        For each model and metric, \textbf{bold} and \underline{underlined} values
        indicate the best and second-best results among the sparse attention methods, respectively.
    }
    \label{tab:quality_efficiency}

    \small
    \setlength{\tabcolsep}{3pt}
    \renewcommand{\arraystretch}{1.0}

    \begin{tabular*}{\textwidth}{
        @{\extracolsep{\fill}}l*{8}{c}@{}
    }
        \toprule
        & \multicolumn{4}{c}{\textbf{Video Fidelity and Quality}}
        & \multicolumn{4}{c}{\textbf{Generation Efficiency}} \\
        \cmidrule(lr){2-5}\cmidrule(lr){6-9}
        \textbf{Method}
        & PSNR (dB)$\uparrow$
        & SSIM$\uparrow$
        & LPIPS$\downarrow$
        & VBench Total$\uparrow$
        & Diff. Speedup$\uparrow$
        & E2E Speedup$\uparrow$
        & Diff. FPS$\uparrow$
        & E2E FPS$\uparrow$ \\
        \midrule

        LongLive (30 s)
        & -- & -- & -- & 80.59 & 1.00$\times$ & 1.00$\times$ & 21.54 & 14.38 \\
        \hspace{0.5em}+ Dummy Forcing
        & 11.54 & 0.42 & 0.46 & 79.70 & 1.28$\times$ & 1.17$\times$ & 27.63 & 16.89 \\
        \hspace{0.5em}+ Forcing-KV
        & 13.05 & 0.50 & 0.37 & 80.52 & 1.25$\times$ & 1.16$\times$ & 26.97 & 16.67 \\
        \hspace{0.5em}+ DASA
        & 13.44 & 0.51 & 0.37 & 80.09 & 1.21$\times$ & 1.13$\times$ & 26.08 & 16.28 \\
        \hspace{0.5em}+ Light Forcing
        & \underline{16.21} & \underline{0.58} & \underline{0.27} & \underline{80.53}
        & \underline{1.38$\times$} & \underline{1.22$\times$} & \underline{29.66} & \underline{17.60} \\
        \hspace{0.5em}+ Ours
        & \textbf{17.84} & \textbf{0.65} & \textbf{0.21} & \textbf{80.68}
        & {\bfseries\boldmath 1.74$\times$} & {\bfseries\boldmath 1.40$\times$}
        & \textbf{37.44} & \textbf{20.10} \\

        \midrule

        Self Forcing (5 s)
        & -- & -- & -- & 82.36 & 1.00$\times$ & 1.00$\times$ & 23.52 & 15.17 \\
        \hspace{0.5em}+ Dummy Forcing
        & \underline{17.97} & \underline{0.68} & \underline{0.16} & 82.03
        & 1.17$\times$ & 1.10$\times$ & 27.45 & 16.73 \\
        \hspace{0.5em}+ Forcing-KV
        & 17.19 & 0.62 & 0.20 & \textbf{82.58} & 1.16$\times$ & 1.10$\times$ & 27.24 & 16.63 \\
        \hspace{0.5em}+ DASA
        & 17.23 & 0.64 & 0.19 & 82.13 & 1.20$\times$ & 1.12$\times$ & 28.34 & 17.05 \\
        \hspace{0.5em}+ Light Forcing
        & 16.83 & 0.60 & 0.21 & 82.00
        & \underline{1.22$\times$} & \underline{1.13$\times$} & \underline{28.80} & \underline{17.20} \\
        \hspace{0.5em}+ Ours
        & \textbf{21.46} & \textbf{0.80} & \textbf{0.07} & \underline{82.30}
        & {\bfseries\boldmath 1.52$\times$} & {\bfseries\boldmath 1.29$\times$}
        & \textbf{35.82} & \textbf{19.51} \\

        \bottomrule
    \end{tabular*}
\end{table*}

\subsection{Experimental Setup}

\textbf{Models and generation settings.}
We evaluate our method on two AR video diffusion models.
We use LongLive~\cite{yang2025longliverealtimeinteractivelong} to study how sparse attention affects generation over a 30-second rollout (120 latent frames, 40 chunks).
To test whether these patterns generalize across AR video diffusion
models, we evaluate our method on 5-second Self Forcing~\cite{huang2025self} rollouts
(21 latent frames, 7 chunks).
Both models produce $832 \times 480$ videos for playback at 16 FPS in chunks of three
latent frames. Once full, the attention window contains one sink chunk,
two recent history chunks, and the current chunk.

\textbf{Baselines.}
We keep pretrained weights fixed and compare four sparse baselines for AR video generation.
1)~\textbf{Dummy Forcing}~\cite{guo2026efficientautoregressivevideodiffusion} assigns head-specific context lengths.
2)~\textbf{Forcing-KV}~\cite{ji2026forcingkvhybridkvcache} applies structured pruning to static heads and similarity-based pruning to dynamic heads.
3)~\textbf{DASA}~\cite{he2026dynamicsawaresparseattentionefficient} adapts computation to local motion.
4)~\textbf{Light Forcing}~\cite{lv2026lightforcingacceleratingautoregressive} selects frames and then blocks within the selected frames.
We use the training-free implementations of DASA and Light Forcing. Light Forcing uses the authors' Triton kernel. All other baselines use FlashAttention-2~\cite{dao2023flashattention2fasterattentionbetter}, including full attention, which provides the reference outputs and dense timing baseline.

\textbf{Offline calibration configuration.}
\begin{itemize}
    \item \textbf{LUT construction.}
    Using full attention on 10 prompts, we build
    LUTs at chunk~4, when the attention window first fills, with an attention-mass target of
    $\tau_{\mathrm{cal}}=0.90$.

    \item \textbf{Head classification.}
    On a separate set of 100 prompts, we evaluate these tables over
    chunks 4--40 for LongLive and 4--7 for Self Forcing.
    We set $\tau_{\mathrm{reuse}}=0.80$ to determine whether a head is template-guided or content-guided.
    24.86\% and 0.21\% heads are determined as content-guided for LongLive and Self Forcing, respectively.

    \item \textbf{Query-specific budgets.}
    For content-guided heads, we set $\tau_{\mathrm{dyn}}=0.90$ to calibrate the number of KV tiles using the same 100 prompts.

    \item \textbf{Overlap-guided history pruning.}
    For template-guided heads, we use an IoU threshold of $0.70$ to decide
    when to prune older history from the table.

\end{itemize}

\textbf{Performance metrics.}
We evaluate generation quality using VBench-Long~\cite{huang2025vbench++}
for LongLive and standard VBench~\cite{Huang_2024_CVPR} for Self Forcing.
To measure fidelity, we pair each video with the full-attention
output from the same model, prompt, and random seed.
We report Peak Signal-to-Noise Ratio (PSNR)~\cite{wang2009mean},
Structural Similarity Index Measure (SSIM)~\cite{wang2004image}, and
Learned Perceptual Image Patch Similarity (LPIPS)~\cite{Zhang_2018_CVPR}, giving each video equal weight.

\textbf{Implementation and timing.}
We measure generation speed on a single NVIDIA H100 GPU.
Our sparse self-attention uses custom Triton kernels with
$128 \times 128$ query--key tiles. Both models use full attention
for the first three chunks and switch to sparse self-attention
at chunk~4.
After warm-up, we measure end-to-end generation time from text
encoding through VAE decoding, including all generation chunks.
We also time the diffusion loop separately.
\begin{figure}[t]
    \centering
    \includegraphics[width=\linewidth]{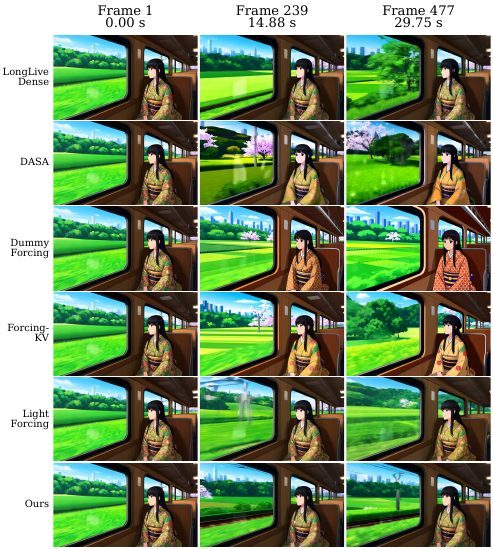}
    \caption{
        Visual comparison on a 30-second LongLive rollout.
        Columns show the first, middle, and final frames.
    }
    \label{fig:longlive_rollout}
\end{figure}

\begin{table*}[t]
    \centering
    \caption{
        Ablation study on 30-second LongLive videos.
        Speedups are relative to full attention.
    }
    \label{tab:longlive_ablation}

    \small
    \setlength{\tabcolsep}{3pt}
    \renewcommand{\arraystretch}{1.0}

    \begin{tabular*}{\textwidth}{
        @{\extracolsep{\fill}}l*{8}{c}@{}
    }
        \toprule
        & \multicolumn{4}{c}{\textbf{Video Fidelity and Quality}}
        & \multicolumn{4}{c}{\textbf{Generation Efficiency}} \\
        \cmidrule(lr){2-5}\cmidrule(lr){6-9}
        \textbf{Method}
        & PSNR (dB)$\uparrow$
        & SSIM$\uparrow$
        & LPIPS$\downarrow$
        & VBench Total$\uparrow$
        & Diff. Speedup$\uparrow$
        & E2E Speedup$\uparrow$
        & Diff. FPS$\uparrow$
        & E2E FPS$\uparrow$ \\
        \midrule

        Full attention
        & -- & -- & -- & 80.59
        & 1.00$\times$ & 1.00$\times$ & 21.54 & 14.38 \\
        Ours (full method)
        & 17.84 & \underline{0.65} & \underline{0.21} & 80.68
        & \underline{1.74$\times$} & \underline{1.40$\times$}
        & \underline{37.44} & \underline{20.10} \\

        \midrule

        All template-guided
        & 15.97 & 0.59 & 0.26 & 80.69
        & {\bfseries\boldmath 1.82$\times$} & {\bfseries\boldmath 1.43$\times$}
        & \textbf{39.12} & \textbf{20.58} \\
        All content-guided
        & \textbf{18.67} & \textbf{0.67} & \textbf{0.20} & \underline{80.97}
        & 1.63$\times$ & 1.35$\times$ & 35.02 & 19.37 \\
        Uniform per-head budget
        & \underline{18.05} & \underline{0.65} & \underline{0.21} & 80.62
        & 1.71$\times$ & 1.38$\times$ & 36.93 & 19.91 \\
        No IoU pruning
        & 17.14 & 0.63 & 0.23 & \textbf{80.99}
        & 1.71$\times$ & 1.38$\times$ & 36.74 & 19.89 \\

        \bottomrule
    \end{tabular*}
\end{table*}
\subsection{Main Results}

Table~\ref{tab:quality_efficiency} reports video quality and generation
speed on LongLive and Self Forcing. VBench measures overall quality,
while we emphasize PSNR, SSIM, and LPIPS against matched full-attention
outputs to assess the effect of sparsification.

\paragraph{Performance on 30 s video generation (LongLive).}
On 30-second LongLive rollouts, our method achieves the best results
on all four quality and fidelity metrics and the largest diffusion and
end-to-end speedups among the sparse methods.
Among all the evaluated methods, our method obtains the best fidelity scores.
It also delivers the fastest speedups for both diffusion and E2E.

\paragraph{Performance on 5 s video generation (Self Forcing).}
To test whether the attention regularities can
also be exploited in another AR model, we apply the same
calibration and inference procedure to Self Forcing.
The full-attention reference uses the same 12-latent window.
Our method again achieves the best fidelity scores among the sparse methods,
alongside the highest end-to-end speedup.
Forcing-KV scores 0.28 points higher than our method on VBench.
These results support the applicability of our distinction beyond LongLive.

\paragraph{Subject Fidelity over Long Rollouts.}
In the rollout shown in Fig.~\ref{fig:longlive_rollout}, our method preserves the green-and-gold floral pattern of the woman’s kimono at 14.88 and 29.75 s.
In the final frame, the color and pattern of the kimono show obvious change with DASA, Dummy Forcing, and Forcing-KV.

\subsection{Ablation Study}

We use our final configuration as the reference for all four ablations
on 30-second LongLive rollouts (Table~\ref{tab:longlive_ablation}).

\noindent\textbf{All template-guided.}
Using fixed LUTs for all heads raises diffusion throughput from 37.44 to 39.12 FPS but worsens LPIPS from 0.21 to 0.26.
For heads whose attention shifts
during the rollout, a fixed table can miss regions that become
important in later chunks.

\noindent\textbf{All content-guided.}
Selecting tiles online for all heads achieves the best fidelity to full attention. However, diffusion throughput falls from 37.44 to 35.02 FPS compared to the full method. Our hybrid policy balances fidelity and speed by reserving online selection for heads whose attention patterns change during rollout.

\noindent\textbf{Uniform per-head budget.}
As expected, in each content-guided head, assigning its largest budget to every query tile raises PSNR by 0.21 dB and lowers diffusion throughput to 36.93 FPS. SSIM and LPIPS are unchanged at the reported precision.

\noindent\textbf{No IoU pruning.}
We disable overlap-guided pruning and retain all historical tiles selected by each template-guided head's {LUT}.
As expected, the extra tiles lower diffusion throughput from 37.44 to
36.74 FPS. PSNR drops by 0.70 dB, while VBench-Long rises by 0.31 points.
One possible explanation is that, as sparse generation proceeds,
the cached keys and values for earlier chunks may diverge from their
full-attention counterparts. The sink tokens are generated using full attention. Pruning overlapping
historical tiles may limit the influence of this divergence and give
the sink tokens more relative attention, bringing the generated frames
closer to the full-attention reference.

\section{Conclusion}
We introduce a training-free sparse attention method. For template-guided heads, it reuses offline tile selections. For content-guided heads, it selects tiles online under offline-calibrated budgets.
It achieves diffusion speedups of $1.74\times$ on LongLive and
$1.52\times$ on Self Forcing, with the best fidelity among the evaluated sparse methods.

\FloatBarrier
\section*{LLM Usage Statement}
We used OpenAI Codex to assist with code implementation and to create
plots for the paper. We also used it to polish the
manuscript and check its formatting and terminology.

\clearpage
\begingroup
\normalfont\normalsize
\pagestyle{plain}
\renewcommand{\dbltopfraction}{.72}
\renewcommand{\textfraction}{.10}
\renewcommand{\dblfloatpagefraction}{.91}
\makeatletter\c@dbltopnumber=3\relax\makeatother
\setlength{\dbltextfloatsep}{10pt plus 2pt minus 2pt}
\setlength{\dblfloatsep}{9pt plus 2pt minus 2pt}
\raggedbottom
\edef\SupFirstPage{\number\value{page}}
\renewcommand{\thepage}{\number\numexpr\value{page}-\SupFirstPage+1\relax}
\hypersetup{pageanchor=false}
\setcounter{section}{0}
\setcounter{subsection}{0}
\renewcommand{\thesection}{\Alph{section}}
\renewcommand{\thesubsection}{\thesection.\arabic{subsection}}

\makeatletter
\newcommand{\SupCite}[1]{\ifcsname LLSupCited@#1\endcsname\else
    \expandafter\gdef\csname LLSupCited@#1\endcsname{}\hypertarget{LLSup.cite.#1}{}\label{LLSup.from.#1}\fi
  [\hyperref[LLSup.bib.#1]{\ref*{LLSup.bib.#1}}]}
\makeatother

\setcounter{figure}{0}
\setcounter{table}{0}
\renewcommand{\thefigure}{S\arabic{figure}}
\renewcommand{\thetable}{S\arabic{table}}
\renewcommand{\theHfigure}{supp.\arabic{figure}}
\renewcommand{\theHtable}{supp.\arabic{table}}
\renewcommand{\theHsection}{supp.\Alph{section}}
\captionsetup{skip=4pt}
\makeatletter
\renewcommand{\paragraph}{\@startsection{paragraph}{4}{\z@}{1.0ex plus .2ex minus .1ex}{-.6em}{\normalfont\normalsize\bfseries}}
\makeatother

\newcommand{\SupEntry}[2]{\par\noindent\hangindent=1.35em\hangafter=1\relax
  \hyperref[#1]{\makebox[1.35em][l]{\textbf{\ref*{#1}}}#2\nobreak\enspace\dotfill\nobreak\hspace{.3em}\pageref*{#1}}\par}
\newcommand{\SupSubEntry}[2]{\par\noindent\hspace*{.75em}\hyperref[#1]{\makebox[2em][l]{\ref*{#1}}#2\nobreak\enspace\dotfill\nobreak\hspace{.3em}\pageref*{#1}}\par}
\newcommand{\SupSweepHeader}[1]{& \multicolumn{3}{c}{Fidelity to full attention} &
    \multicolumn{1}{c}{Quality} & \multicolumn{6}{c}{Generation efficiency} &
    \multicolumn{4}{c}{Calibrated policy} \\
  \cmidrule(lr){2-4}\cmidrule(lr){5-5}\cmidrule(lr){6-11}\cmidrule(l){12-15}
  #1 & \shortstack{PSNR\\(dB)$\uparrow$} & SSIM$\uparrow$ & LPIPS$\downarrow$ & \shortstack{VBench-Long\\total (\%)$\uparrow$} &
  \shortstack{Diff.\\speedup$\uparrow$} & \shortstack{E2E\\speedup$\uparrow$} &
  \shortstack{Diff.\\FPS$\uparrow$} & \shortstack{E2E\\FPS$\uparrow$} &
  \shortstack{Diff.\\(s)$\downarrow$} & \shortstack{E2E\\(s)$\downarrow$} &
  TG & CG & $\bar{\kappa}$ & \shortstack{Pruned\\TG} \\}
\twocolumn[{\begin{@twocolumnfalse}
{\centering \Large\bfseries\thetitle\par
 \vspace{4pt}\normalfont\large Supplementary Material\par}
\vspace{5pt}
{\noindent\large\bfseries Contents\par}
\vspace{3pt}
\begingroup
\small\hypersetup{linkcolor=black}
\noindent\begin{minipage}[t]{.48\linewidth}
\SupEntry{sec:supp_implementation}{Implementation Details}
\SupSubEntry{sec:supp_ours_implementation}{Sparse Attention}
\SupSubEntry{sec:supp_baselines}{LongLive Baselines}
\SupSubEntry{sec:supp_self_forcing_baselines}{Self Forcing Baselines}
\SupSubEntry{sec:supp_eval_timing}{Quality Evaluation and Inference Timing}
\end{minipage}\hfill
\begin{minipage}[t]{.48\linewidth}
\SupEntry{sec:supp_longlive_thresholds}{Sensitivity to Offline Calibration Thresholds in LongLive}
\SupSubEntry{sec:supp_scan_cal}{LUT Construction}
\SupSubEntry{sec:supp_scan_reuse}{Head Classification}
\SupSubEntry{sec:supp_scan_dyn}{Query-Specific Budgets}
\SupSubEntry{sec:supp_scan_iou}{Overlap-Guided Historical Pruning}
\end{minipage}\par\vspace{3pt}
\noindent\begin{minipage}[t]{.48\linewidth}
\SupEntry{sec:lut-calibration-size}{Sensitivity to LUT Calibration Set Size}
\SupEntry{sec:supp_limits}{Limitations and Future Work}
\end{minipage}\hfill
\begin{minipage}[t]{.48\linewidth}
\SupEntry{sec:supp_examples}{Sampled Frames from Paired LongLive Rollouts}
\noindent\hyperref[sec:supp_refs]{References\nobreak\enspace\dotfill\nobreak\hspace{.3em}\pageref*{sec:supp_refs}}\par
\end{minipage}\par
\endgroup
\vspace{5pt}\hrule height .35pt\vspace{6pt}\end{@twocolumnfalse}}]

\section{Implementation Details}\label{sec:supp_implementation}
\subsection{Sparse Attention}\label{sec:supp_ours_implementation}

\paragraph{Token layout.}
In both LongLive~\SupCite{yang2025longliverealtimeinteractivelong} and Self Forcing~\SupCite{huang2025self}, each chunk contains three latent frames with 1,560 tokens per frame. We tile each chunk independently into 37 tiles of width 128. The last tile has 72 valid tokens and 56 padding positions. A full window has 37 query tiles from the current chunk and 148 key--value (KV) tiles from the sink, two history chunks, and the current chunk. A lookup table (LUT) stores relative positions, so a tile index can refer to a different historical chunk as the window advances. We exclude padding from pooling and attention.

\paragraph{Offline calibration and online selection.}
We build LUTs from full-attention rollouts on 10 prompts and use 100 separate prompts for head classification and query-specific budgets. We store a policy for each of four denoising steps and the clean KV update. The budget tensor has shape \(5\times30\times12\times37\) (phase, layer, head, query tile).
As in the main paper, we number chunks starting at~1.
The first three chunks use full attention. Starting with chunk~4, template-guided (TG) heads read tile indices from the LUT. Content-guided (CG) heads pool queries and keys by tile and subtract the mean key over all valid window tokens from each pooled key. For query tile \(q\), they select the top \(\kappa_q\) KV tiles by pooled dot product, using the offline budget for that query tile and breaking ties in favor of the smaller tile index. For each original query token, both head types attend to the original keys and values at the selected positions.

\paragraph{Historical pruning at a tile boundary.}
For a TG head that meets the intersection-over-union (IoU) criterion, the pruning
boundary can fall inside a KV tile. For example, tile~98 in
Fig.~\ref{fig:supp_iou_boundary}(a) contains 48 keys from the older
latent $H_5$ and 80 from the latest historical latent $H_6$. Pruning
exactly at this boundary would keep only the latter 80 keys.

A direct implementation uses two kernel variants. If any head in a layer
requires token-level masking for a given phase, that layer uses a dedicated
kernel. For each affected head, the kernel checks token positions in every
selected tile, masks K/V loads for excluded positions, and omits their
scores from the softmax. The query--key product still spans the full
$128 \times 128$ block. In LongLive, 94 of the 150 layer--phase pairs
require this kernel, and the remaining 56 use the standard kernel.

We therefore prune whole tiles (Sec.~5.4 of the main paper), which is shown in the bottom of Fig.~\ref{fig:supp_iou_boundary}(a).
We use the same pruned LUT but keep every valid key in a boundary-crossing tile.
In the example above, this retains 48 additional keys and lets all
150 layer--phase pairs use the standard kernel with only its padding
mask. Both implementations retain the KV cache. On an H100, switching
from token-level masking to whole-tile pruning reduces diffusion-loop
latency from 13.20 to 12.74\,s (3.48\%) and end-to-end latency from
24.21 to 23.74\,s (1.94\%) per 30-second LongLive video
(Fig.~\ref{fig:supp_iou_boundary}(b)).

\begin{figure*}[tp]\centering
\includegraphics[width=.97\linewidth]{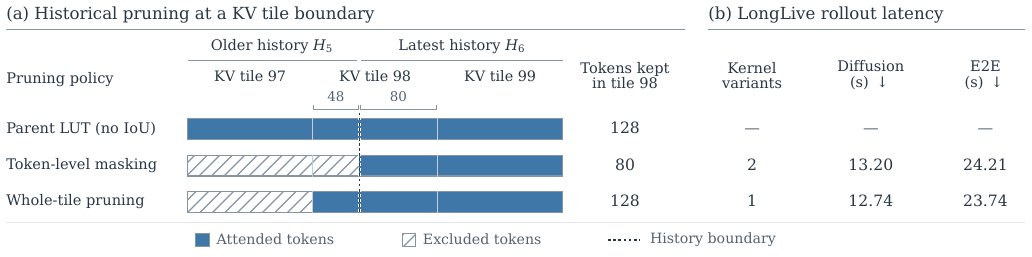}
\caption{\textbf{Historical pruning at a tile boundary.} (a) Three adjacent KV tiles selected at denoising step~1 (zero-based layer~7, head~10, query tile~12). Tile~98 contains 48 tokens from historical latent \(H_5\) and 80 from \(H_6\). (b) Kernel variants and diffusion-loop and end-to-end (E2E) latency for a 30-second LongLive rollout on an H100.}
\label{fig:supp_iou_boundary}
\end{figure*}

\subsection{LongLive Baselines}\label{sec:supp_baselines}
We keep the LongLive weights and output resolution (\(832\times480\)) fixed and use the training-free variants of Dynamics-Aware Sparse Attention (DASA) and Light Forcing. Table~\ref{tab:supp_baseline_impl} gives the primary H100 configurations. The full-attention reference uses FlashAttention-2 (FA2)~\SupCite{dao2023flashattention2fasterattentionbetter} with a 12-latent-frame window. Table~\ref{tab:supp_baseline_impl} summarizes the four sparse baselines.

\begin{table*}[tp]
\centering\small
\caption{\textbf{LongLive baseline configurations.} Chunks are numbered from~1. Head groups are installed at the end of the indicated chunk's clean KV update.
Frame counts refer to latent frames. All four methods use FA2 for H100 generator cross-attention.}
\label{tab:supp_baseline_impl}
\setlength{\tabcolsep}{0pt}
\renewcommand{\arraystretch}{1.15}
\begin{tabular}{@{}p{.152\linewidth}@{\hspace{.018\linewidth}}p{.336\linewidth}@{\hspace{.018\linewidth}}p{.350\linewidth}@{\hspace{.018\linewidth}}p{.108\linewidth}@{}}
\toprule
Method & Sparse selection & History and KV cache & \shortstack[l]{Self-attention\\(H100)} \\
\midrule
Dummy Forcing~\SupCite{guo2026efficientautoregressivevideodiffusion}
& \raggedright Online grouping in chunk~3 assigns 180 of 360 heads to the dummy group.
& \raggedright Dummy heads attend to the current chunk and the last frame of the preceding chunk.
& FA2 \\
Forcing-KV~\SupCite{ji2026forcingkvhybridkvcache}
& \raggedright The authors' inference preset is used for H100 timing, paired fidelity, and VBench-Long. Offline head assignments are applied at the end of chunk~3.
& \raggedright 12-frame local window with one sink frame. The 18 candidate groups (260 tokens each) are ranked by cross-frame key similarity. The 6 lowest-scoring groups are retained (retention ratio 0.33).
& FA2 \\
DASA~\SupCite{he2026dynamicsawaresparseattentionefficient}
& \raggedright Motion threshold 0.90, \(3\times3\) search and dilation. Shallow/deep KV similarity thresholds 0.80/0.30.
& \raggedright Maximum token age 6. Each layer has 18,720 token slots, with the first 4,680 protected during eviction.
& FA2 \\
Light Forcing~\SupCite{lv2026lightforcingacceleratingautoregressive}
& \raggedright Target/base sparsity 0.85/0.95. Select frames, then attention blocks.
& \raggedright 12-frame window. Retain 3 historical frames (1 sink, 1 recent, 1 dynamically selected).
& Triton \(64\times64\) \\
\bottomrule
\end{tabular}
\end{table*}

\paragraph{Dummy Forcing.}
We assign heads online from attention scores at the clean KV update of chunk~3. All heads subsequently attend to the current chunk. Dummy heads also attend to the preceding chunk's last latent frame. Each remaining head also attends to either the video's first latent frame or the entire preceding chunk of three latent frames. E2E timing includes head assignment and cache allocation.

\paragraph{Forcing-KV.}
The authors' LongLive inference preset is used for H100 timing, paired fidelity, and VBench-Long. The offline head assignments are applied at the end of the clean KV update for chunk~3. Each latent frame is divided into six groups of 260 tokens. Within each chunk, the six groups with the lowest cosine similarity between keys in adjacent frames are retained (6 of 18 groups).
All 40 chunks are included in H100 timing. PSNR, SSIM, and LPIPS are computed over all 477 decoded frames per video. The same complete videos are used for VBench-Long.

\paragraph{DASA.}
We use the authors' training-free token selection and KV compression code. We match motion in a \(3\times3\) neighborhood and dilate the mask with a \(3\times3\) kernel. The KV similarity threshold decreases with depth (Table~\ref{tab:supp_baseline_impl}). We retain tokens whose similarity falls below the threshold or whose age reaches the limit and keep the most recent frames in full.

\paragraph{Light Forcing.}
We use the authors' long-video sparsity schedule and historical frame budget. Queries attend to selected blocks from the retained history and the current chunk. To evaluate Light Forcing at the same $832 \times 480$ output resolution as the other methods, we pad each latent frame from 1,560 to 1,600 tokens for the $64 \times 64$ Triton kernel. We exclude the padding positions from both block pooling and softmax.

\subsection{Self Forcing Baselines}
\label{sec:supp_self_forcing_baselines}

We use the released chunk-wise Self Forcing DMD checkpoint (EMA weights)
and its four-step denoising schedule to generate \(832\times480\) videos.
The released 5-second inference configuration attends to the entire
available history and the current chunk. For the full-attention
reference in Table~1 of the main paper, we use the same 12-latent-frame
window as in our LongLive experiments, with the first three latent frames
retained as sinks. Table~\ref{tab:supp_self_forcing_baselines} summarizes the
four sparse baselines. For Self Forcing VBench evaluation, we generate one video
at a time from each original prompt and sample seed.

\begin{table*}[tp]
\centering\small
\caption{\textbf{Self Forcing baseline configurations.} Chunks are numbered from~1. Head groups are installed at the end of the indicated chunk's clean KV update.
Frame counts refer to latent frames. All four methods use FA2 for H100 generator cross-attention.}
\label{tab:supp_self_forcing_baselines}
\setlength{\tabcolsep}{0pt}
\renewcommand{\arraystretch}{1.15}
\begin{tabular}{@{}p{.152\linewidth}@{\hspace{.018\linewidth}}p{.336\linewidth}@{\hspace{.018\linewidth}}p{.350\linewidth}@{\hspace{.018\linewidth}}p{.108\linewidth}@{}}
\toprule
Method & Sparse selection & History and KV cache & \shortstack[l]{Self-attention\\(H100)} \\
\midrule
Dummy Forcing~\SupCite{guo2026efficientautoregressivevideodiffusion}
& \raggedright Online grouping in chunk~2 assigns 180 of 360 heads to the dummy group.
& \raggedright Dummy heads attend to the current chunk and the last frame of the preceding chunk.
& FA2 \\
Forcing-KV~\SupCite{ji2026forcingkvhybridkvcache}
& \raggedright Offline head assignments are applied at the end of chunk~2 under the authors' inference preset (H100 timing) and at the end of chunk~3 under their VBench preset (paired fidelity and VBench).
& \raggedright Local window disabled, one sink frame retained. The 18 candidate groups (260 tokens each) are ranked by cross-frame key similarity. The 6 lowest-scoring groups are retained (retention ratio 0.33).
& FA2 \\
DASA~\SupCite{he2026dynamicsawaresparseattentionefficient}
& \raggedright Motion threshold 0.95, \(3\times3\) search and dilation. Shallow/deep KV similarity thresholds 0.85/0.30.
& \raggedright Maximum token age 4. Each layer has 18,720 token slots, with the first 4,680 protected during eviction.
& FA2 \\
Light Forcing~\SupCite{lv2026lightforcingacceleratingautoregressive}
& \raggedright Target/base sparsity 0.88/0.98. Select frames, then attention blocks.
& \raggedright 12-frame window. Retain 6 historical frames (1 sink, 2 recent, 3 dynamically selected).
& Triton \(64\times64\) \\
\bottomrule
\end{tabular}
\end{table*}

\begin{figure*}[tp]\centering
\includegraphics[width=.95\linewidth]{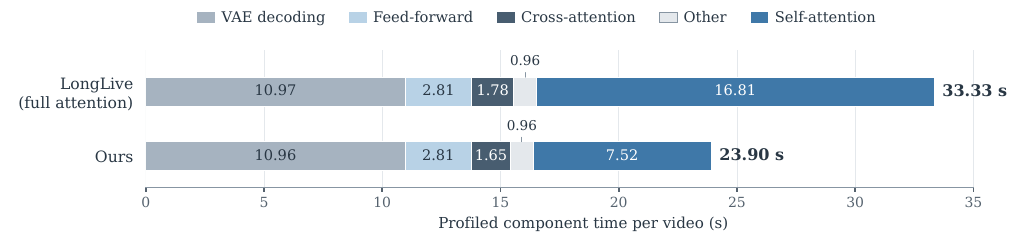}
\caption{\textbf{LongLive inference time by component.} Component profiling uses a separate pass. Labels show seconds per 477-frame video.}
\label{fig:supp_component_profile}
\end{figure*}

\paragraph{Dummy Forcing.}
We use the authors' online head classification and KV allocation code.
After classification, dummy heads attend to the current chunk and the last
latent frame of the preceding chunk.

\paragraph{Forcing-KV.}
The authors' Self Forcing inference preset is used for H100 timing, and their VBench preset is used for both paired fidelity and VBench. The offline head assignments are applied at the end of the clean KV update for chunk~2 under the inference preset and chunk~3 under the VBench preset. In both presets, the authors' dynamic KV selection code is used, one sink frame is retained, and the local attention window is disabled.
All seven chunks are included in H100 timing. PSNR, SSIM, and LPIPS are computed over all 81 decoded frames per video. The same complete videos are used for VBench.

\paragraph{DASA.}
We use the authors' training-free token selection and KV compression with
their released Self Forcing thresholds. The search and dilation
neighborhoods are both \(3\times3\). We match each layer's cache capacity
to that of the 12-frame full-attention reference.

\paragraph{Light Forcing.}
We evaluate the training-free variant with the frozen Self Forcing
checkpoint in place of the authors' post-trained generator. We recompute
the authors' per-chunk sparsity schedule for our window and apply their
two-stage selection, first choosing historical frames and then attention
blocks from the retained history and current chunk. To
generate at the same \(832\times480\) resolution as the other methods, we
pad each latent frame from 1,560 to 1,600 tokens for the \(64\times64\)
Triton kernel and exclude padding from block pooling and softmax.

\subsection{Quality Evaluation and Inference Timing}
\label{sec:supp_eval_timing}

\paragraph{Video quality and paired fidelity.}
Both backbones generate \(832\times480\) video at 16 FPS with three latent frames per chunk. LongLive decodes 120 latent frames (40 chunks) to 477 RGB frames (29.81\,s). Self Forcing~\SupCite{huang2025self} decodes 21 latent frames (7 chunks) to 81 RGB frames (5.06\,s). We use VBench-Long~\SupCite{huang2025vbench++} for LongLive and standard VBench~\SupCite{Huang_2024_CVPR} for Self Forcing.

For each backbone and sparse method, we pair 6,220 videos with full-attention outputs generated from the same prompts and seeds. For each pair, peak signal-to-noise ratio (PSNR)~\SupCite{wang2009mean} is computed in decibels from the mean squared error over all frames, pixels, and RGB channels. We average frame-level structural similarity (SSIM)~\SupCite{wang2004image} and learned perceptual image patch similarity (LPIPS)~\SupCite{Zhang_2018_CVPR} over each video, using AlexNet for LPIPS. Each video pair has equal weight in the final mean.

\begin{table*}[tp]\centering\small\setlength{\tabcolsep}{2.1pt}\renewcommand{\arraystretch}{1.21}
\caption{\textbf{Effect of the LUT construction target.} We fix $\tau_{\mathrm{reuse}}=0.80$, $\tau_{\mathrm{dyn}}=0.90$, and $\tau_{\mathrm{iou}}=0.70$.}
\label{tab:supp_scan_cal}
\begin{tabular*}{\linewidth}{@{\extracolsep{\fill}}l*{14}{r}@{}}
\toprule
\SupSweepHeader{$\tau_{\mathrm{cal}}$}
\midrule
0.75 & 18.27 & 0.6604 & 0.2140 & \underline{80.88} & 1.63$\times$ & 1.35$\times$ & 35.10 & 19.42 & 13.59 & 24.56 & 52 & 1748 & 61.65 & 0 \\
0.80 & \underline{18.30} & \underline{0.6614} & 0.2132 & \textbf{80.92} & 1.62$\times$ & 1.34$\times$ & 34.99 & 19.34 & 13.63 & 24.67 & 61 & 1739 & 61.93 & 0 \\
0.85 & \textbf{18.48} & \textbf{0.6664} & \textbf{0.2041} & 80.82 & \underline{1.69$\times$} & \underline{1.38$\times$} & \underline{36.48} & \underline{19.78} & \underline{13.08} & \underline{24.11} & 735 & 1065 & 60.16 & 56 \\
0.90$^{*}$ & 17.84 & 0.6483 & \underline{0.2128} & 80.68 & \textbf{1.74$\times$} & \textbf{1.40$\times$} & \textbf{37.44} & \textbf{20.10} & \textbf{12.74} & \textbf{23.74} & 1377 & 423 & 59.44 & 172 \\
0.95 & 17.88 & 0.6472 & 0.2151 & 80.48 & \underline{1.69$\times$} & \underline{1.38$\times$} & 36.44 & \underline{19.78} & 13.09 & \underline{24.11} & 1647 & 153 & 49.25 & 299 \\
\bottomrule
\end{tabular*}
\end{table*}

\begin{table*}[tp]\centering\small\setlength{\tabcolsep}{2.1pt}\renewcommand{\arraystretch}{1.21}
\caption{\textbf{Effect of the head classification threshold.} We fix $\tau_{\mathrm{cal}}=0.90$, $\tau_{\mathrm{dyn}}=0.90$, and $\tau_{\mathrm{iou}}=0.70$.}
\label{tab:supp_scan_reuse}
\begin{tabular*}{\linewidth}{@{\extracolsep{\fill}}l*{14}{r}@{}}
\toprule
\SupSweepHeader{$\tau_{\mathrm{reuse}}$}
\midrule
0.70 & 16.92 & 0.6143 & 0.2375 & 80.65 & \textbf{1.79$\times$} & \textbf{1.42$\times$} & \textbf{38.60} & \textbf{20.41} & \textbf{12.36} & \textbf{23.38} & 1714 & 86 & 55.73 & 179 \\
0.75 & 17.38 & 0.6298 & 0.2264 & \underline{80.68} & \underline{1.76$\times$} & \underline{1.40$\times$} & \underline{37.83} & \underline{20.19} & \underline{12.61} & \underline{23.62} & 1604 & 196 & 62.00 & 179 \\
0.80$^{*}$ & 17.84 & 0.6483 & 0.2128 & \underline{80.68} & 1.74$\times$ & \underline{1.40$\times$} & 37.44 & 20.10 & 12.74 & 23.74 & 1377 & 423 & 59.44 & 172 \\
0.85 & \textbf{18.70} & \textbf{0.6729} & \textbf{0.1976} & 80.65 & 1.68$\times$ & 1.37$\times$ & 36.12 & 19.70 & 13.21 & 24.22 & 899 & 901 & 57.94 & 131 \\
0.90 & \underline{18.65} & \underline{0.6714} & \underline{0.2030} & \textbf{80.95} & 1.63$\times$ & 1.35$\times$ & 35.04 & 19.35 & 13.61 & 24.65 & 38 & 1762 & 61.20 & 0 \\
\bottomrule
\end{tabular*}
\end{table*}

\paragraph{H100 inference timing.}
The primary timing suite uses one H100, bfloat16 (BF16), and a batch size of one. Both backbones use the same 20 prompts in a fixed order with seed~0 for each prompt. After warm-up, we run separate E2E and diffusion-loop passes. E2E timing spans text encoding, generation, variational autoencoder (VAE) decoding, and output normalization. It excludes video encoding and file I/O. Diffusion-loop timing starts after initial cache allocation and includes all four denoising steps, the clean KV update, and any online sparse selection in every chunk. We synchronize the GPU at timing boundaries. Throughput is the number of decoded frames per video (477 or 81) divided by the mean elapsed time. Speedup is full-attention latency divided by sparse latency for the same backbone and timing scope.

Each generator forward pass includes self-attention, cross-attention, and
feed-forward computation. The diffusion-loop timer also covers scheduler
operations and latent writes between forward passes, while VAE decoding takes
place after the loop.

\paragraph{Component-wise inference time.}
In the separate profiling pass (Fig.~\ref{fig:supp_component_profile}), total time falls from 33.33 to 23.90\,s per LongLive video. Self-attention time falls from 16.81 to 7.52\,s, accounting for 9.29\,s of the 9.43\,s difference. VAE decoding takes 10.96\,s and becomes the largest component. The profiled totals exceed the E2E latencies implied by Table~1 of the main paper by about 0.16 and 0.17\,s, respectively. These small differences in timing may arise from the timer itself.

\section{Sensitivity to Offline Calibration Thresholds in LongLive}\label{sec:supp_longlive_thresholds}

Starting from the default LongLive configuration in Table~1 of the main paper, we vary one of the four calibration thresholds at a time and evaluate fidelity on the same 6,220 video pairs.

\begin{table*}[tp]\centering\small\setlength{\tabcolsep}{2.1pt}\renewcommand{\arraystretch}{1.21}
\caption{\textbf{Effect of the coverage target for query-specific budgets.} We fix $\tau_{\mathrm{cal}}=0.90$, $\tau_{\mathrm{reuse}}=0.80$, and $\tau_{\mathrm{iou}}=0.70$.}
\label{tab:supp_scan_dyn}
\begin{tabular*}{\linewidth}{@{\extracolsep{\fill}}l*{14}{r}@{}}
\toprule
\SupSweepHeader{$\tau_{\mathrm{dyn}}$}
\midrule
0.80 & 17.39 & 0.6343 & 0.2246 & \textbf{80.70} & \textbf{1.77$\times$} & \textbf{1.41$\times$} & \textbf{38.06} & \textbf{20.28} & \textbf{12.53} & \textbf{23.52} & 1377 & 423 & 38.79 & 172 \\
0.85 & 17.63 & 0.6423 & 0.2179 & \textbf{80.70} & \underline{1.75$\times$} & \underline{1.40$\times$} & \underline{37.61} & 20.09 & \underline{12.68} & 23.75 & 1377 & 423 & 47.47 & 172 \\
0.90$^{*}$ & \underline{17.84} & \underline{0.6483} & \underline{0.2128} & \underline{80.68} & 1.74$\times$ & \underline{1.40$\times$} & 37.44 & \underline{20.10} & 12.74 & \underline{23.74} & 1377 & 423 & 59.44 & 172 \\
0.95 & \textbf{17.96} & \textbf{0.6519} & \textbf{0.2095} & 80.66 & 1.69$\times$ & 1.38$\times$ & 36.43 & 19.79 & 13.09 & 24.11 & 1377 & 423 & 77.49 & 172 \\
\bottomrule
\end{tabular*}
\end{table*}

\begin{table*}[tp]\centering\small\setlength{\tabcolsep}{2.1pt}\renewcommand{\arraystretch}{1.21}
\caption{\textbf{Effect of the threshold for overlap-guided historical pruning.} We fix $\tau_{\mathrm{cal}}=0.90$, $\tau_{\mathrm{reuse}}=0.80$, and $\tau_{\mathrm{dyn}}=0.90$.}
\label{tab:supp_scan_iou}
\begin{tabular*}{\linewidth}{@{\extracolsep{\fill}}l*{14}{r}@{}}
\toprule
\SupSweepHeader{$\tau_{\mathrm{iou}}$}
\midrule
0.50 & 17.47 & 0.6379 & 0.2244 & 80.59 & \textbf{1.77$\times$} & \textbf{1.41$\times$} & \textbf{38.17} & \textbf{20.29} & \textbf{12.50} & \textbf{23.51} & 1377 & 423 & 59.44 & 669 \\
0.60 & \underline{17.81} & \underline{0.6453} & \underline{0.2169} & 80.24 & \underline{1.76$\times$} & \underline{1.40$\times$} & \underline{37.90} & \underline{20.20} & \underline{12.58} & \underline{23.61} & 1377 & 423 & 59.44 & 384 \\
0.70$^{*}$ & \textbf{17.84} & \textbf{0.6483} & \textbf{0.2128} & 80.68 & 1.74$\times$ & \underline{1.40$\times$} & 37.44 & 20.10 & 12.74 & 23.74 & 1377 & 423 & 59.44 & 172 \\
0.80 & 17.30 & 0.6347 & 0.2263 & \underline{80.91} & 1.71$\times$ & 1.38$\times$ & 36.77 & 19.87 & 12.97 & 24.01 & 1377 & 423 & 59.44 & 28 \\
0.90 & 17.15 & 0.6294 & 0.2335 & \textbf{81.06} & 1.70$\times$ & 1.38$\times$ & 36.69 & 19.83 & 13.00 & 24.06 & 1377 & 423 & 59.44 & 1 \\
\bottomrule
\end{tabular*}
\end{table*}

\paragraph{Calibration and timing.}
We build LUTs from chunk~4 of the same 10 full-attention rollouts and calibrate head types and budgets on a separate, fixed set of 100 prompts over chunks~4--40. All sweeps use full attention for the first three chunks and whole-tile pruning once the KV window is full. The default thresholds are
\((\tau_{\mathrm{cal}},\tau_{\mathrm{reuse}},\tau_{\mathrm{dyn}},\tau_{\mathrm{iou}})=(0.90,0.80,0.90,0.70)\).
Timing follows Sec.~\ref{sec:supp_eval_timing}. We normalize diffusion-loop and E2E throughput to the full-attention LongLive baselines of 21.54 and 14.38 FPS.

\paragraph{Reading the sweep tables.}
The TG and CG columns report the numbers of head assignments across five phases, 30 layers, and 12 heads. The default has 358 CG assignments in the four denoising steps (24.86\% of 1,440) and 65 in the cache update, giving 423 of 1,800 overall. \(\bar{\kappa}\) is the mean number of KV tiles per CG query tile. The Pruned TG column counts TG assignments subject to historical pruning. An asterisk marks the default. Bold and underlined entries mark the best and second-best distinct fidelity or efficiency values at the displayed precision.

\subsection{LUT Construction}\label{sec:supp_scan_cal}

Fidelity to full attention varies non-monotonically with \(\tau_{\mathrm{cal}}\), with all three metrics reaching their best values at 0.85 (18.48\,dB PSNR, 0.6664 SSIM, and 0.2041 LPIPS in Table~\ref{tab:supp_scan_cal}). Throughput peaks at 0.90, at 37.44 diffusion FPS and 20.10 end-to-end FPS. Lowering the target to 0.75 produces smaller LUTs that cover less attention mass, so fewer heads pass the reuse threshold. CG assignments requiring online tile selection rise from 423 to 1,748, and diffusion throughput falls to 35.10 FPS. Raising the target from 0.90 to 0.95 reduces CG assignments to 153, but expands the LUTs used by TG heads. Among the 1,377 assignments classified as TG at both targets, the mean number of KV tiles retained per query tile after pruning rises from 45.67 to 57.55, consistent with the drop to 36.44 diffusion FPS.

\subsection{Head Classification}\label{sec:supp_scan_reuse}

Lowering \(\tau_{\mathrm{reuse}}\) allows heads whose LUTs cover less attention mass to reuse those LUTs. Fewer heads therefore select tiles online, leading to a higher speedup. Lowering the threshold from 0.85 to 0.70 reduces CG assignments from 901 to 86 and raises diffusion throughput from 36.12 to 38.60 FPS, while PSNR falls from 18.70 to 16.92\,dB. Among the thresholds tested in Table~\ref{tab:supp_scan_reuse}, 0.85 yields the highest PSNR and SSIM and the lowest LPIPS.

\begin{table*}[tp]\centering\small\setlength{\tabcolsep}{2.1pt}\renewcommand{\arraystretch}{1.21}
\caption{\textbf{Effect of LUT calibration set size on LongLive.} We fix all four thresholds at their defaults. The LUT tiles column gives the mean number of KV tiles retained per query tile before pruning (out of 148). The best and second-best fidelity, VBench-Long, and efficiency values are shown in bold and underlined, respectively.}
\label{tab:supp_lut_prompt_count}\label{tab:lut-size-assets}\label{tab:lut-size-quality}
\begin{tabular*}{\linewidth}{@{\extracolsep{\fill}}l*{13}{r}@{}}
\toprule
 & \multicolumn{3}{c}{Fidelity to full attention} & \multicolumn{1}{c}{Quality} & \multicolumn{4}{c}{Generation efficiency} & \multicolumn{5}{c}{Calibrated policy} \\
\cmidrule(lr){2-4}\cmidrule(lr){5-5}\cmidrule(lr){6-9}\cmidrule(l){10-14}
\shortstack[l]{LUT\\prompts} & \shortstack{PSNR\\(dB)$\uparrow$} & SSIM$\uparrow$ & LPIPS$\downarrow$ & \shortstack{VBench-Long\\total (\%)$\uparrow$} & \shortstack{Diff.\\FPS$\uparrow$} & \shortstack{E2E\\FPS$\uparrow$} & \shortstack{Diff.\\(s)$\downarrow$} & \shortstack{E2E\\(s)$\downarrow$} & \shortstack{LUT\\tiles} & TG & CG & $\bar{\kappa}$ & \shortstack{Pruned\\TG} \\
\midrule
10  & 17.84 & 0.6483 & 0.2128 & \underline{80.68} & \textbf{37.44} & \textbf{20.10} & \textbf{12.74} & \textbf{23.74} & 45.89 & 1377 & 423 & 59.44 & 172 \\
100 & \underline{17.94} & \underline{0.6520} & \underline{0.2123} & \textbf{80.74} & 37.16 & 20.01 & 12.84 & 23.84 & 48.19 & 1459 & 341 & 56.56 & 183 \\
200 & \textbf{18.12} & \textbf{0.6572} & \textbf{0.2077} & 80.55 & \underline{37.19} & \underline{20.02} & \underline{12.83} & \underline{23.83} & 48.31 & 1460 & 340 & 57.78 & 170 \\
\bottomrule
\end{tabular*}
\end{table*}

\subsection{Query-Specific Budgets}\label{sec:supp_scan_dyn}

Increasing \(\tau_{\mathrm{dyn}}\) gives each CG query tile a larger budget for selecting KV tiles, which results in better fidelity but less speedup. The same 423 assignments remain CG throughout the sweep. Raising the target from 0.80 to 0.95 nearly doubles the mean budget \(\bar{\kappa}\), from 38.79 to 77.49 KV tiles per query tile, and reduces diffusion throughput from 38.06 to 36.43 FPS. Fidelity improves across the tested targets: PSNR rises from 17.39 to 17.96\,dB, SSIM rises from 0.6343 to 0.6519, and LPIPS falls from 0.2246 to 0.2095 (Table~\ref{tab:supp_scan_dyn}).

\subsection{Overlap-Guided Historical Pruning}\label{sec:supp_scan_iou}

Lowering \(\tau_{\mathrm{iou}}\) makes more TG assignments eligible to prune historical KV tiles, leading to less computation and better speedup. As the threshold falls from 0.90 to 0.50, the number of pruned TG assignments rises from 1 to 669, and diffusion throughput increases from 36.69 to 38.17 FPS. Fidelity peaks at an intermediate pruning level. Among the thresholds in Table~\ref{tab:supp_scan_iou}, \(\tau_{\mathrm{iou}}=0.70\) yields the highest PSNR (17.84\,dB) and SSIM (0.6483) and the lowest LPIPS (0.2128). Lowering the threshold further to 0.50 increases diffusion throughput from 37.44 to 38.17 FPS, while PSNR falls to 17.47\,dB, SSIM falls to 0.6379, and LPIPS rises to 0.2244.

\section{Sensitivity to LUT Calibration Set Size}\label{sec:lut-calibration-size}
\paragraph{Experimental setup.}
We construct LongLive LUTs at the 90\% attention-mass target with 10, 100, or 200 prompts. The 10-prompt configuration uses the original calibration set. We draw 100 prompts from a separate pool of 900 and extend this set with another 100 from the remaining 800, using seed~42 for each draw. For every LUT, we use the same 100 held-out prompts to classify heads and calibrate CG budgets.

\paragraph{Quality and inference cost.}
The original 10-prompt LUT achieves 17.84\,dB PSNR on LongLive.
The 100- and 200-prompt LUTs yield modest fidelity gains, reaching
17.94 and 18.12\,dB, respectively, while VBench-Long shows no
consistent improvement (Table~\ref{tab:supp_lut_prompt_count}).
Across all three configurations, the calibrated policies
assign 76.5--81.1\% of head--phase pairs to TG, and E2E latency
ranges from 23.74 to 23.84\,s. These results support using 10 prompts
for LUT construction on LongLive and are consistent with the
cross-prompt stability of attention patterns observed in the main paper.

\newpage
\section{Limitations and Future Work}\label{sec:supp_limits}
On 30-second LongLive rollouts, enabling overlap-guided historical pruning raises diffusion throughput from 36.74 to 37.44 FPS and improves PSNR against the full-attention output by 0.70\,dB. The VBench-Long score falls by 0.31 points (Table~2 of the main paper). The cause of the fidelity increase remains unclear. We plan to measure how cached keys and values diverge across sparse and full-attention rollouts and whether pruning changes the attention mass assigned to sink tokens.

\section{Sampled Frames from Paired LongLive Rollouts}
\label{sec:supp_examples}
We compare videos generated by LongLive using both full attention and our sparse attention method, with the prompt and random seed held fixed for each pair. Sparse attention can introduce small differences in early predictions. Because later frames depend on earlier predictions, these differences can propagate through the rollout and become more apparent over time. In the examples shown, both methods depict the prompted subjects and actions, even as the subjects’ positions, poses, or timing of motion diverge.

\begingroup
\newcommand{\LLDetailPlateHeight}{\textheight}
\newlength{\LLDetailPlateWidth}
\newlength{\LLDetailPlateCell}
\newcommand{\LLDetailPlateHead}[2]{\makebox[\LLDetailPlateCell][c]{\textsf{#1\,s}\,\textperiodcentered\,Frame\,#2}}
\newcommand{\LLDetailPlateCenter}[1]{\nointerlineskip\hbox to \textwidth{\hss#1\hss}}
\newenvironment{LLDetailComparisonPlate}[3]{\par\nointerlineskip\vbox to \dimexpr\LLDetailPlateHeight-1pt\relax\bgroup
  \hsize=\textwidth\linewidth=\textwidth\parindent=0pt
  \setlength{\LLDetailPlateWidth}{#1\textwidth}\setlength{\LLDetailPlateCell}{\dimexpr\LLDetailPlateWidth/6\relax}\def\LLDetailPromptSize{#2}\def\LLDetailPromptLead{#3}\LLDetailPlateCenter{\fontsize{7.1}{8}\selectfont
    \LLDetailPlateHead{0.00}{1}\LLDetailPlateHead{5.94}{96}\LLDetailPlateHead{11.88}{191}\LLDetailPlateHead{17.88}{287}\LLDetailPlateHead{23.81}{382}\LLDetailPlateHead{29.75}{477}}\vskip 3pt
}{\par\egroup}
\newcommand{\LLDetailMethodStrip}[2]{\LLDetailPlateCenter{\fontsize{9}{10}\selectfont #1}\vskip 1.5pt
  \LLDetailPlateCenter{#2}}
\newcommand{\LLDetailVideoPair}[3]{\LLDetailMethodStrip{LongLive dense}{#1}\vskip 2.2pt
  \LLDetailMethodStrip{Ours}{#2}\vskip 3.3pt
  \LLDetailPlateCenter{\vbox{\hsize=.98\textwidth\parindent=0pt
    \fontsize{\LLDetailPromptSize}{\LLDetailPromptLead}\selectfont
    \rightskip=0pt plus 1em\hyphenpenalty=10000
    \noindent\textbf{Prompt:} #3\par}}}
\newcommand{\LLDetailSampleGap}{\vskip 5pt plus 1fil}
\newcommand{\LLDetailCaptionGap}{\vskip 1pt plus .12fil}

\begin{figure*}[p]
  \begin{LLDetailComparisonPlate}{.98}{9.5}{11.4}
    \LLDetailVideoPair
      {\includegraphics[width=\LLDetailPlateWidth]{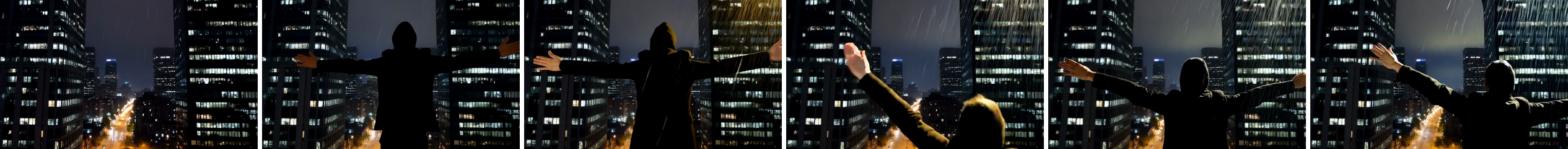}}
      {\includegraphics[width=\LLDetailPlateWidth]{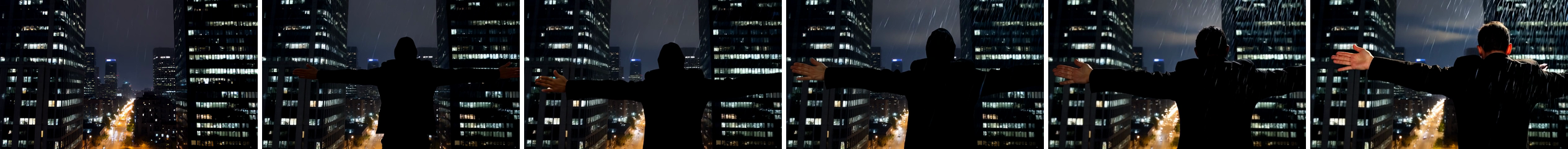}}
      {A continuous rain of dark silhouetted human figures falls against the backdrop of a bustling city skyline at night; one figure suddenly spreads its arms wide, momentarily breaking the uniformity of the descent. Tall skyscrapers with glowing windows and streetlights casting a soft glow provide a stark contrast to the falling shadows. The high-angle shot captures the scale of the city below, with the blur conveying the sense of movement and rain. long\mbox{-}shot static}\LLDetailSampleGap
    \LLDetailVideoPair
      {\includegraphics[width=\LLDetailPlateWidth]{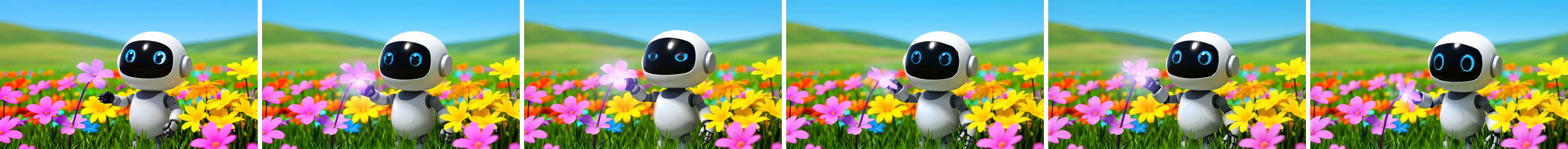}}
      {\includegraphics[width=\LLDetailPlateWidth]{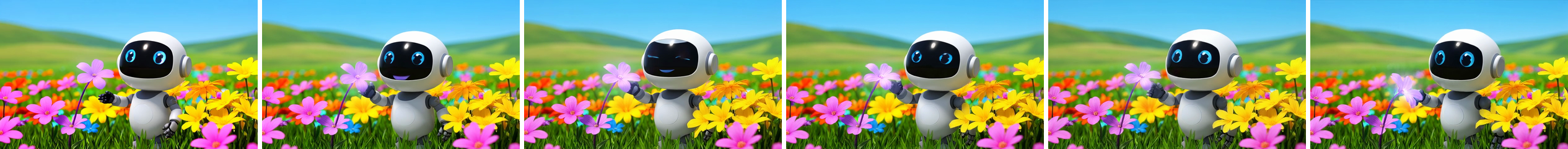}}
      {A cute, small robot with a friendly expression standing in a vibrant field of colorful flowers; the robot reaches out a small arm to gently touch a delicate purple petal, causing the flower to glow softly. The robot's large expressive eyes light up with curiosity as it continues to sway, now moving closer to a cluster of yellow blooms. The clear blue sky above and rolling hills in the distance provide a serene backdrop to this joyful exploration. mid\mbox{-}shot slow\mbox{-}pan}\LLDetailSampleGap
    \LLDetailVideoPair
      {\includegraphics[width=\LLDetailPlateWidth]{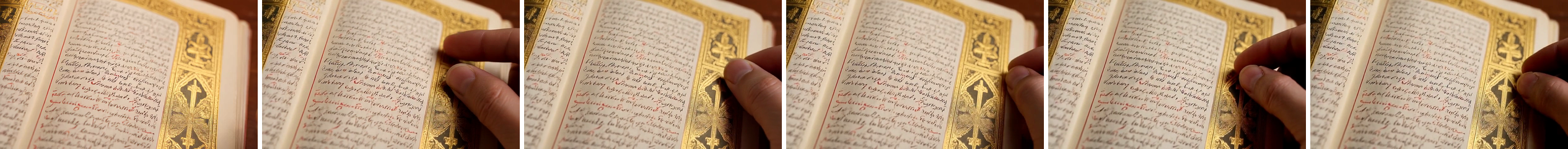}}
      {\includegraphics[width=\LLDetailPlateWidth]{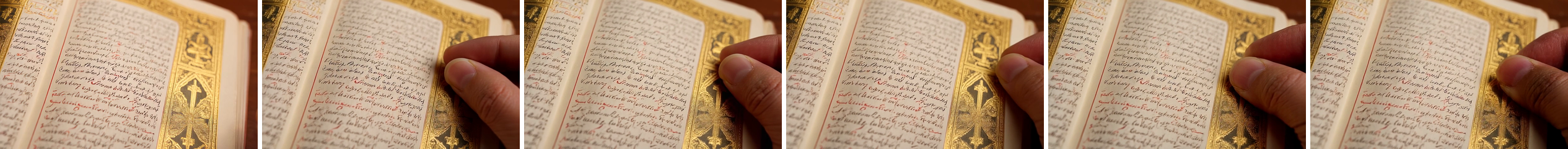}}
      {A beautifully illustrated page from the Holy Bible in Portuguese, featuring elegant calligraphy and intricate gold leaf borders. The text is displayed in a classic serif font, with verses highlighted in red ink. An illuminated letter at the beginning of each chapter is adorned with religious motifs such as angels and crosses. The background remains a soft parchment color, giving the image a timeless and reverent feel as a finger gently traces the lines of the scripture. medium close-up slow-dolly}\LLDetailCaptionGap
    \caption{\textbf{LongLive dense and sparse attention.}
    }
    \label{fig:longlive-pairs-1}
  \end{LLDetailComparisonPlate}
\end{figure*}

\begin{figure*}[p]
  \begin{LLDetailComparisonPlate}{.98}{9.5}{11.4}
    \LLDetailVideoPair
      {\includegraphics[width=\LLDetailPlateWidth]{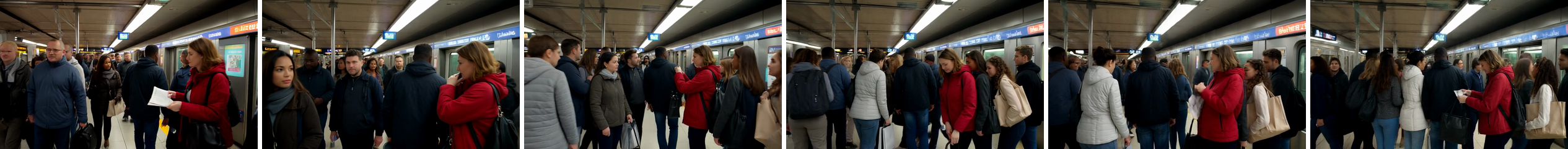}}
      {\includegraphics[width=\LLDetailPlateWidth]{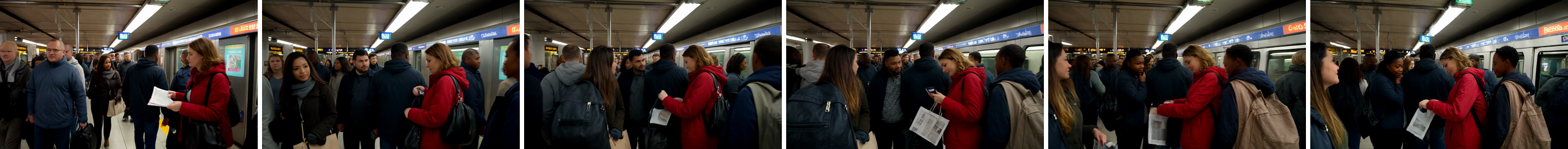}}
      {A bustling subway platform during the evening rush hour, filled with a diverse crowd pressing together tightly. The scene captures a mix of people from various races and ages, all dressed in casual urban attire. Some are walking briskly, others are holding their phones or reading newspapers, and many are carrying briefcases or backpacks. A woman in a red jacket pulls out her train pass, scanning the crowd for an open turnstile as she adjusts her bag. The background shows a busy station with flickering fluorescent lights, advertisements, and signs in multiple languages. The atmosphere is energetic yet tense, with the sound of announcements and footsteps blending together. medium\mbox{-}wide slow\mbox{-}pan}\LLDetailSampleGap
    \LLDetailVideoPair
      {\includegraphics[width=\LLDetailPlateWidth]{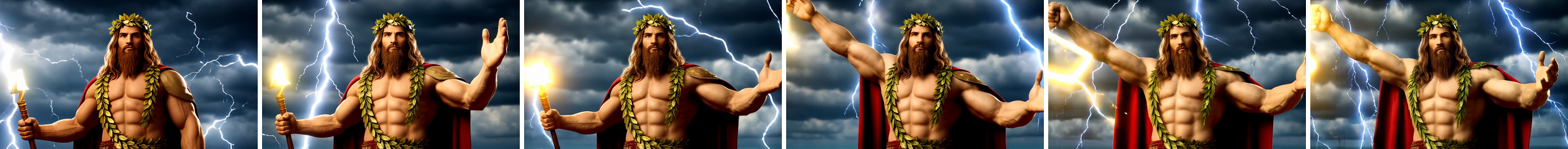}}
      {\includegraphics[width=\LLDetailPlateWidth]{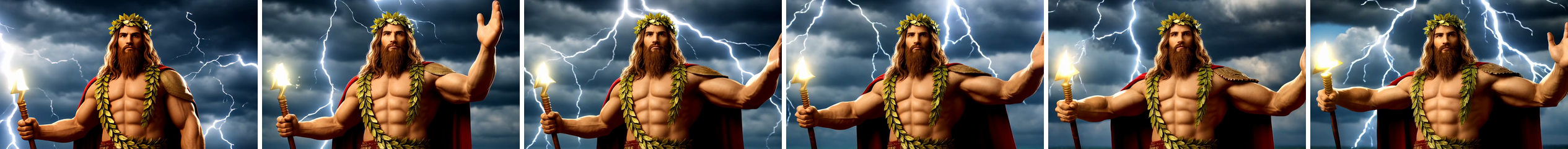}}
      {A majestic Greek god Zeus depicted in a powerful stance, holding a glowing thunderbolt in his right hand. He has a regal appearance with long flowing hair and a beard, adorned in traditional Greek attire including a toga-like robe and a wreath of oak leaves. His facial expression exudes authority and strength. The scene is set against a dramatic backdrop of stormy clouds with lightning bolts illuminating the sky. Zeus raises his left arm, palm out, as if commanding the storm. The lighting emphasizes the dynamic energy of the scene, capturing the essence of power and divinity. close-up slow-pan}\LLDetailSampleGap
    \LLDetailVideoPair
      {\includegraphics[width=\LLDetailPlateWidth]{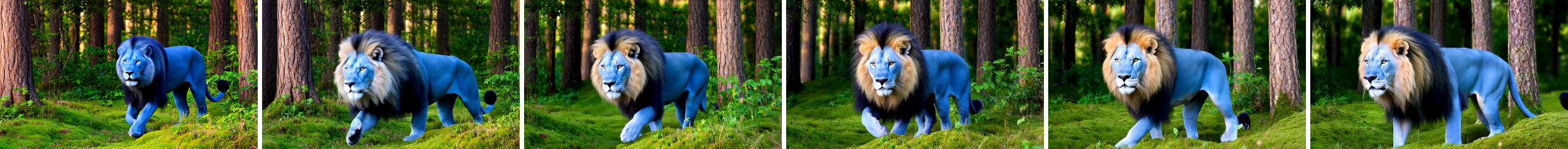}}
      {\includegraphics[width=\LLDetailPlateWidth]{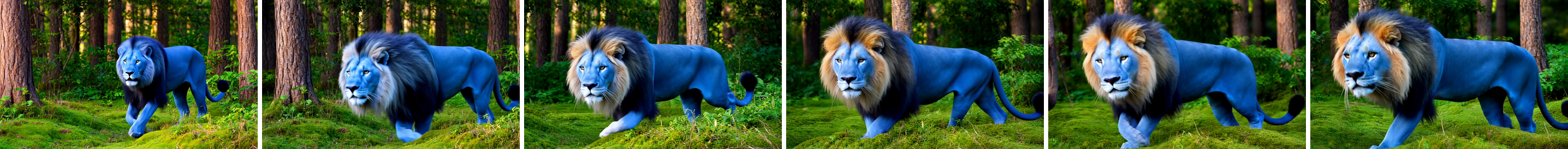}}
      {A majestic blue lion running slowly through a dense forest; the lion suddenly lifts its head, sniffing the air with nostrils flaring, alert to some unseen scent. The forest remains filled with tall trees, dappled sunlight filtering through the canopy, and soft moss-covered ground. Its eyes narrow with concentration, and the vibrant blue fur contrasts sharply against the green foliage as it continues its graceful run. medium\mbox{-}wide slow\mbox{-}dolly}\LLDetailCaptionGap
    \caption{\textbf{LongLive dense and sparse attention.}
    }
    \label{fig:longlive-pairs-2}
  \end{LLDetailComparisonPlate}
\end{figure*}

\begin{figure*}[p]
  \begin{LLDetailComparisonPlate}{.98}{9.5}{11.4}
    \LLDetailVideoPair
      {\includegraphics[width=\LLDetailPlateWidth]{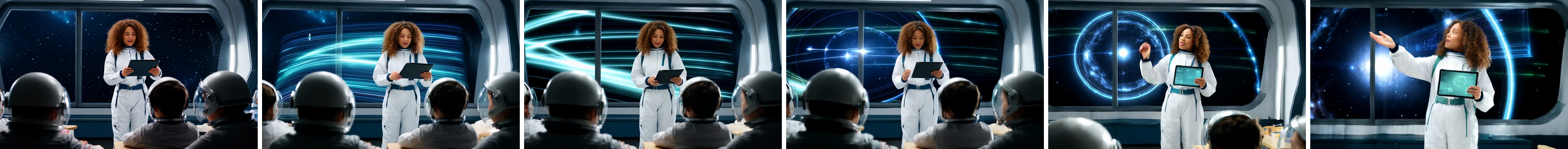}}
      {\includegraphics[width=\LLDetailPlateWidth]{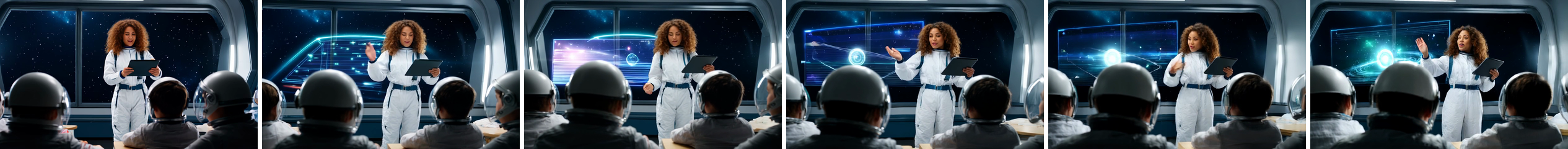}}
      {A science fiction classroom set in space, featuring a dedicated teacher floating mid-air while giving a lesson; the teacher reaches out to adjust a floating tablet, pulling it closer to demonstrate a formula. Her curly brown hair floats gently around her face as she speaks with renewed vigor, the holographic projector casting shifting patterns of light across her spacesuit. Students lean forward, their helmets reflecting the distant stars visible through large windows. The camera slowly moves upward, capturing the dynamic interaction between teacher and technology. wide slow\mbox{-}tilt}\LLDetailSampleGap
    \LLDetailVideoPair
      {\includegraphics[width=\LLDetailPlateWidth]{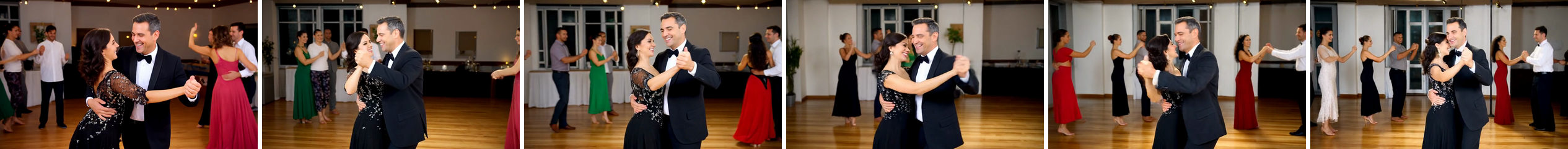}}
      {\includegraphics[width=\LLDetailPlateWidth]{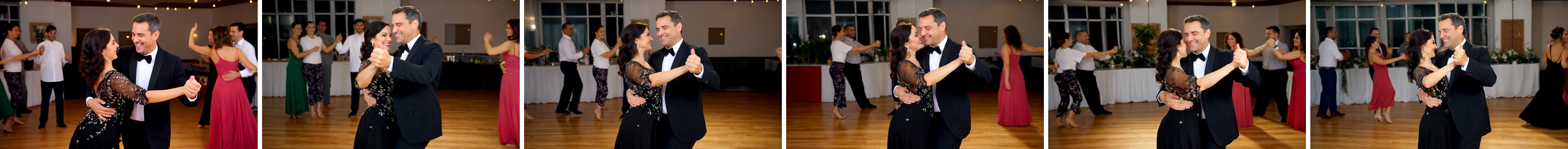}}
      {Pablo Motos, a well-known Spanish television presenter, spins his dance partner around with a wide grin, continuing his graceful Bachata routine. Other dancers swirl and step in the background, enhancing the vibrant energy of the social event. The camera tilts slightly upward, capturing the joyous expressions and fluid motions of the couple as they move in perfect sync. mid\mbox{-}shot tilt\mbox{-}up}\LLDetailSampleGap
    \LLDetailVideoPair
      {\includegraphics[width=\LLDetailPlateWidth]{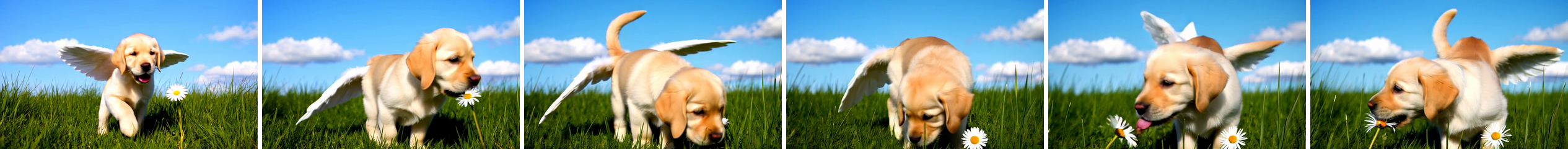}}
      {\includegraphics[width=\LLDetailPlateWidth]{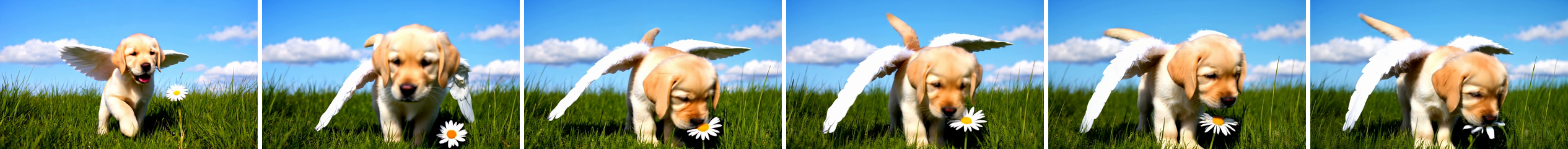}}
      {A serene video featuring a golden Labrador Retriever puppy with angel wings gently fluttering. The puppy has a joyful expression, wagging its tail happily as it skips forward a few more steps. It pauses to sniff a delicate wildflower, its wings dipping slightly with each movement. The clear blue sky and fluffy clouds above contrast beautifully with the soft green grass and swaying tall grass around it. Mid-shot dolly-forward}\LLDetailCaptionGap
    \caption{\textbf{LongLive dense and sparse attention.}
    }
    \label{fig:longlive-pairs-3}
  \end{LLDetailComparisonPlate}
\end{figure*}

\begin{figure*}[p]
  \renewcommand{\LLDetailPlateHeight}{.74\textheight}
  \begin{LLDetailComparisonPlate}{.98}{9.5}{11.4}
    \LLDetailVideoPair
      {\includegraphics[width=\LLDetailPlateWidth]{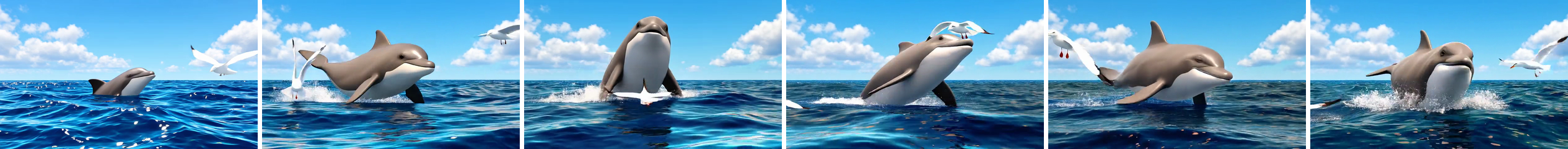}}
      {\includegraphics[width=\LLDetailPlateWidth]{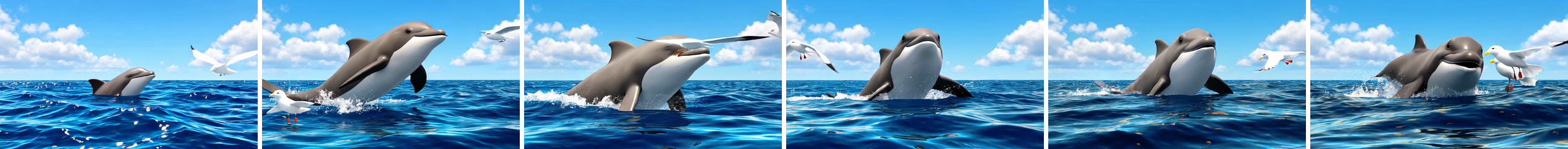}}
      {A playful dolphin leaps out of the sea, waving its tail and fin at the audience as if greeting them enthusiastically. The dolphin is sleek and shiny, with smooth gray skin and a joyful expression. As it arcs gracefully through the air, a seagull swoops down curiously, circling around the dolphin before flying away. The ocean is vibrant, with sparkling waves and sunlight reflecting off the water's surface. The background features a clear blue sky and white clouds. The scene is captured in stunning 8K HD quality, showcasing the realism and fluidity of the dolphin's movements. wide slow-pan}\LLDetailSampleGap
    \LLDetailVideoPair
      {\includegraphics[width=\LLDetailPlateWidth]{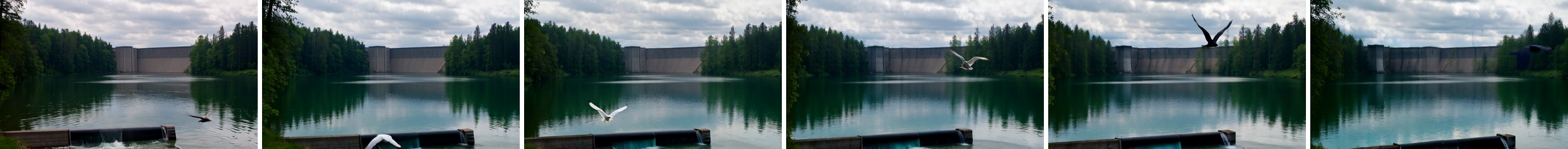}}
      {\includegraphics[width=\LLDetailPlateWidth]{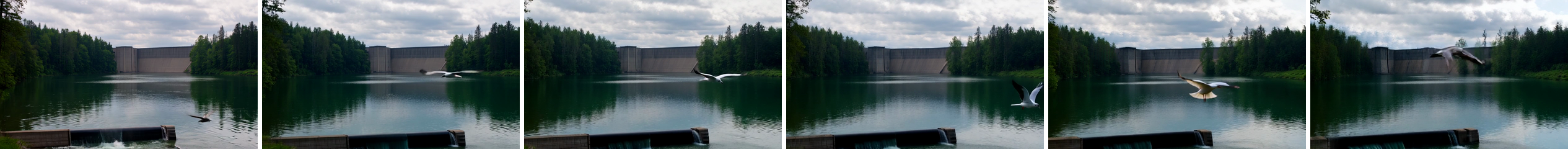}}
      {A serene landscape featuring a tranquil lake, a large dam, and a spillway in the foreground; a bird takes flight from the edge of the spillway, its wings slicing through the gentle cascade. The lake reflects the calm surface of the water, surrounded by lush greenery and tall trees. The dam stands prominently in the middle ground, showcasing its massive structure made of concrete and stone. Soft shadows play across the scene as clouds drift overhead, adding a subtle dance of light and shade. wide slow-pan}\LLDetailCaptionGap
    \caption{\textbf{LongLive dense and sparse attention.}
    }
    \label{fig:longlive-pairs-4}
  \end{LLDetailComparisonPlate}
\end{figure*}
\endgroup
\clearpage

\phantomsection\label{sec:supp_refs}
\pdfbookmark[1]{References}{LLSup.references}
\begingroup
\small
\makeatletter
\edef\LLSupSavedNatCounter{\number\c@NAT@ctr}
\let\LLSupOrigBibliography\thebibliography
\def\thebibliography#1{\edef\LLSupBibSecondColumn{\number\numexpr #1/2+1\relax}\LLSupOrigBibliography{#1}}
\def\bibitem{\@ifnextchar[{\LLSupBibItem}{\LLSupBibItem[]}}
\long\def\LLSupBibItem[#1]#2#3\par{\advance\c@NAT@ctr\@ne
  \ifnum\c@NAT@ctr=\LLSupBibSecondColumn\relax
    \ifnum\c@NAT@ctr>1\relax\newpage\fi
  \fi
  \item[\@biblabel{\number\c@NAT@ctr}]\phantomsection\edef\@currentlabel{\number\c@NAT@ctr}\label{LLSup.bib.#2}#3\unskip\space\hyperlink{LLSup.cite.#2}{\pageref*{LLSup.from.#2}}\par}

\global\c@NAT@ctr=\LLSupSavedNatCounter\relax
\makeatother
\endgroup

\clearpage
\endgroup

\end{document}